\PassOptionsToPackage{svgnames}{xcolor}
\PassOptionsToPackage{shortlabels}{enumitem}
\PassOptionsToPackage{comma,authoryear,compress}{natbib}
\documentclass[11pt,letterpaper]{mystyle}
\usepackage[all]{hypcap}
\hypersetup{
  colorlinks=true,
  urlcolor=TinaCrimson,
  linkcolor=TinaCrimson,
  citecolor=YaleBlue
}
\renewcommand*{\backrefalt}[4]{%
    \ifcase #1 \footnotesize{(Not cited.)}%
    \or        \footnotesize{(Cited on page~#2.)}%
    \else      \footnotesize{(Cited on pages~#2.)}%
    \fi}

\newcommand{\argmax}{\mathop{\rm argmax}}

\usepackage{url}            %
\usepackage{booktabs}       %
\usepackage{multirow}    
\usepackage{amsfonts}       %
\usepackage{nicefrac}       %
\usepackage{microtype}      %
\usepackage{natbib}
\usepackage{enumitem}
\usepackage{hhline}
\usepackage{makecell}
\usepackage{pifont}

\usepackage{graphicx} %
\usepackage{caption}
\usepackage{subcaption}
\usepackage{amsmath}
\usepackage{amsthm}
\usepackage{amssymb}
\usepackage{tikz}
\usepackage{xcolor}
\usepackage{float}
\usetikzlibrary{arrows}

\allowdisplaybreaks

\usepackage{mathrsfs}

\usepackage{algorithm}
\usepackage{algorithmic}
\usepackage{hyperref}
\usepackage{bm}

\allowdisplaybreaks

\newcolumntype{C}[1]{>{\centering\arraybackslash}m{#1}}

\newcommand{\expect}{\mathbb{E}}

\newtheorem{thm}{Theorem}

\newtheorem{prop}{Proposition} 
 
\newtheorem{defn}{Definition}

\newtheorem{rem}{Remark}

\usepackage[capitalize]{cleveref}
\crefname{thm}{Theorem}{Theorems}
\crefname{lem}{Lemma}{Lemmas}
\crefname{cor}{Corollary}{Corollaries}
\crefname{prop}{Proposition}{Propositions}
\crefname{asmp}{Assumption}{Assumptions}
\crefname{defn}{Definition}{Definitions}
\crefname{oracle}{Oracle}{Oracles}
\crefname{fact}{Fact}{Facts}
\crefname{conj}{Conjecture}{Conjectures}
\crefname{rem}{Remark}{Remarks}
\crefname{example}{Example}{Examples}
\crefname{condition}{Condition}{Conditions}
\crefname{exercise}{Exercise}{Exercises}
\crefname{algorithm}{Algorithm}{Algorithms}
\crefname{table}{Table}{Tables}
\crefname{figure}{Figure}{Figures}
\crefname{section}{Section}{Sections}
\crefname{subsection}{Section}{Sections}
\crefname{appendix}{Appendix}{Appendices}
\crefname{mess}{Message}{Messages}
\crefname{claim}{Claim}{Claims}
\crefname{question}{Question}{Questions}
\crefname{case}{Case}{Cases}

\definecolor{red}{rgb}{1, 0, 0}

\definecolor{green}{rgb}{0, 1, 0}

\definecolor{blue}{rgb}{0, 0, 1}

\definecolor{orange}{rgb}{1, 0.4, 0.0}

\input{packages/math_commands}
\usepackage{hyperref}
\usepackage{url}
\usepackage[most]{tcolorbox}

\newcommand{\lse}{\operatorname{LSE}}
\newcommand{\rlhf}{\operatorname{RLHF}}
\newcommand{\dpo}{\operatorname{DPO}}

\newcommand{\prefdata}{\mathcal{D}^{\mathrm{pref}}}
\newcommand{\piref}{\pi^{\operatorname{ref}}}
\newcommand{\rmax}{R_{\max}}
\newcommand{\rmin}{R_{\min}}

\usepackage{wrapfig}

\definecolor{issueblue}{HTML}{315F8C}
\definecolor{issueorange}{HTML}{A85A20}
\newtcolorbox{aibox}[2]{
  breakable,
  colback=#1!5,
  colframe=#1,
  colbacktitle=#1,
  coltitle=white,
  fonttitle=\bfseries,
  title={#2},
  boxrule=0.6pt,
  arc=1mm,
  left=1.5mm,
  right=1.5mm,
  top=1mm,
  bottom=1mm
}

\usepackage[most]{tcolorbox}

\tcbset{
  aibox/.style={
    width=\linewidth,
    top=7pt,
    bottom=2pt,
    colback=blue!6!white,
    colframe=black,
    colbacktitle=black,
    enhanced,
    center,
    attach boxed title to top left={yshift=-0.1in,xshift=0.15in},
    boxed title style={boxrule=0pt,colframe=white,},
  }
}
\newtcolorbox{AIbox}[2][]{aibox,title=#2,#1}
\newtcolorbox{questionbox}{
  colback=gray!5,
  colframe=black,
  boxrule=0.6pt,
  arc=2pt,
  left=6pt,
  right=6pt,
  top=6pt,
  bottom=6pt
}

\title{Value-Flow DPO: Single-Stage Preference Optimization Provably Equivalent to RLHF}

\makeatletter
\renewcommand\AB@affilsepx{\\\protect\Affilfont}
\makeatother
\author[1,2,*]{Tian~Xu}
\author[1,2,*]{Bohan~Yang}
\author[1,2]{Chenyang~Wang}
\author[1,2]{Runze~Wang}
\author[1,2]{Zhiheng~Yao}
\author[1,2]{Yi-Chen~Li}
\author[1,2]{Pengyuan~Wang}
\author[1,2,$\dagger$]{Yang~Yu}
\affil[1]{National Key Laboratory for Novel Software Technology, Nanjing University, China}
\affil[2]{School of Artificial Intelligence, Nanjing University, China}

\begin{document}

\begin{abstract}
Direct preference optimization (DPO) aligns language models in a single training stage, offering a simpler and more stable alternative to the two-stage pipeline of reinforcement learning from human feedback (RLHF). Yet despite being derived from the RLHF objective, DPO fails to reproduce the desirable properties of RLHF: it learns only from offline preference data without on-policy learning, and it does not effectively regularize the policy toward the reference model. In this paper, we first prove that DPO provably deviates from RLHF in both respects. We then trace this inequivalence to a gap in DPO's derivation: the change of variables from rewards to Q-functions silently drops the reward-boundedness constraint that makes RLHF's KL-regularized RL stage well posed. Reinstating this constraint, which takes the form of a Bellman constraint on Q-functions, yields Value-Flow Direct Preference Optimization (VfDPO). We prove that VfDPO is equivalent to RLHF and thus inherits its bound on the divergence from the reference policy. Crucially, the Bellman constraint induces a value flow, from which VfDPO takes its name: it propagates both the successor Q-values and the reference log-probability into the current Q-value, carrying out KL-regularized RL through dynamic programming. Experiments show that VfDPO clearly outperforms DPO and its variants, while keeping the policy closer to the reference model and mitigating the forgetting of general capabilities. To our knowledge, VfDPO is the first single-stage preference optimization method that is provably equivalent to RLHF.
\end{abstract}

\maketitle

\begingroup
  \renewcommand{\thefootnote}{$*$}
  \footnotetext{Equal contribution.}
  \renewcommand{\thefootnote}{$\dagger$}
  \footnotetext{Corresponding author. Email: \href{mailto:yuy@nju.edu.cn}{yuy@nju.edu.cn}.}
\endgroup

\vspace{-0.1cm}
\section{Introduction}
\vspace{-0.1cm}

Reinforcement learning from human feedback (RLHF) \citep{christiano2017deep} is a central paradigm for aligning large language models (LLMs) with human preferences. It proceeds in two stages: a reward model is first learned from human preference data, and the policy is then optimized against this reward using KL-regularized reinforcement learning. RLHF has been instrumental in the development of leading LLMs such as ChatGPT \citep{ouyang2022training} and Claude \citep{bai2022training}.

However, this two-stage pipeline is complex and often unstable to train. Direct preference optimization (DPO) \citep{rafailov2023direct, rafailov2024r} addresses these issues by collapsing the two stages into one. Specifically, DPO exploits the closed-form solution to the KL-regularized RL problem: a change of variables from rewards to policies turns the reward-learning objective into an objective defined directly over policies. The resulting supervised objective is simple and stable to optimize, and has inspired numerous variants \citep{azar2024general, hong2024orpo, meng2024simpo}.

Although DPO is derived from the RLHF objective, several studies find that it fails to reproduce the desirable properties of RLHF. First, DPO learns only from a fixed, offline preference dataset, whereas RLHF can draw on additional on-policy rollouts to reduce estimation error and thereby achieve better performance \citep{li2023policy}. This offline training has also been identified as a partial cause of the squeezing effect, a failure mode unique to DPO in which the probabilities of both the preferred and the dispreferred responses decrease during training \citep{ren2025learning, razin2025unintentional}. Second, DPO tends to overfit the preference data and does not effectively constrain the policy's divergence from the reference model, so it may forget knowledge encoded in the reference model \citep{azar2024general, xu2024dpo, fisch2025robust}.

Despite these empirical findings, a theoretical understanding of the gap between DPO and RLHF remains limited. \citet{yang2026conditional} prove that when the reference policy conflicts with the preference data, RLHF, owing to its regularization toward the reference policy, may learn a policy that contradicts the preferences, whereas DPO follows the preference data. This result is consistent with the observation that DPO does not effectively constrain divergence from the reference model, but it does not identify the source of this discrepancy. \citet{shi2026understanding, swamy2026all} show that DPO and RLHF are equivalent under the idealized condition that the reward class of RLHF and the policy class of DPO are isomorphic. However, neither work examines whether this condition holds in general or how it can be enforced. These gaps motivate the following question:
\begin{AIbox}{Question}
What is the theoretical source of the discrepancy between DPO and RLHF, and can it be eliminated to obtain a single-stage method that is provably equivalent to RLHF?
\end{AIbox}

\textbf{Contributions.} This paper answers this question affirmatively through a systematic theoretical analysis of DPO. Our contributions are threefold.

First, we put the two empirical discrepancies between DPO and RLHF discussed above on a rigorous theoretical footing. Regarding on-policy learning, we prove that RLHF can identify the optimal action at states absent from the preference dataset, since its on-policy rollouts carry the training signal to the states the policy visits; DPO, whose training signal is confined to the preference data, leaves the policy at such states arbitrary (\cref{prop:no_on_policy_improvement}). Regarding reference regularization, we prove that the DPO policy can drift arbitrarily far from the reference policy no matter how the regularization coefficient is tuned, whereas the RLHF policy always stays within a bound that tightens as the coefficient grows (\cref{prop:dpo_uncontrolled_kl}). These results turn previously observed empirical gaps into provable differences, establishing that DPO is not equivalent to RLHF.

Second, we pinpoint the root cause of this inequivalence in DPO's derivation and eliminate it, restoring equivalence with RLHF. Specifically, we find that the key step of the derivation, a change of variables from rewards to Q-functions (which in turn determine policies), silently drops the reward-boundedness constraint that makes RLHF's KL-regularized RL stage well posed. In the space of Q-functions, this constraint takes the form of a Bellman constraint, and reinstating it yields \emph{Value-Flow Direct Preference Optimization} (VfDPO). We prove that VfDPO is equivalent to RLHF and therefore inherits its bound on the divergence from the reference policy (\cref{thm:equivalence}). In practice, VfDPO enforces the Bellman constraint through a temporal-difference (TD) penalty \citep{sutton1988learning} evaluated on on-policy rollouts. This penalty induces a \emph{value flow}, after which the method is named: it propagates both the successor Q-values and the reference log-probability into the current Q-value, thereby carrying out KL-regularized RL through dynamic programming. To our knowledge, VfDPO is the first single-stage preference optimization method that is provably equivalent to RLHF.

Third, we validate these theoretical claims through experiments on LLM alignment, with three main findings. (i) \emph{Improved alignment performance:} on standard preference benchmarks, VfDPO consistently outperforms DPO and its variants on almost all metrics. This shows that the value flow turns on-policy rollouts into concrete performance gains. (ii) \emph{Effective reference regularization and reduced forgetting:} VfDPO keeps the policy markedly closer to the reference model than DPO throughout training, as predicted by \cref{thm:equivalence}. This regularization in turn mitigates the forgetting of general capabilities, eliminating the alignment tax: whereas DPO falls 3.76 points below the reference model on average, VfDPO exceeds the reference model by 0.27 points. (iii) \emph{Mitigated squeezing effect:} VfDPO substantially slows the decline in the log-probabilities of both preferred and dispreferred responses, confirming that its on-policy learning counteracts this failure mode of DPO's offline training.

\vspace{-0.1cm}
\section{Preliminaries}
\label{sec:preliminaries}
\vspace{-0.1cm}

\textbf{Markov Decision Process.}
We adopt a reinforcement learning (RL) perspective and consider a finite-horizon Markov decision process (MDP) $\gM = \langle \gS, \gA, r, P, \rho, H \rangle$, where $\gS$ is the state space, $\gA$ is the action space, $H$ is the horizon, and $\rho$ is the initial state distribution. Each trajectory begins with an initial state $s_1 \sim \rho$. At each step $h \in [H]$, the agent selects an action $a_h \in \gA$ according to a policy $\pi(\cdot | s_h)$ and receives a reward $r(s_h, a_h) \in [\rmin, \rmax]$. The environment then transitions to the next state $s_{h+1} \sim P(\cdot|s_h, a_h)$, and the trajectory terminates after $H$ steps. Language generation can be formalized as an MDP: the action space is the vocabulary, each state is the prompt followed by the tokens generated so far, and the transition appends the generated token to the current state, i.e., $s_{h+1} = s_h \oplus a_h$, where $\oplus$ denotes concatenation. Following RL convention, we refer to the LLM as a policy $\pi$ and use the two terms interchangeably.

\textbf{Reinforcement Learning from Human Feedback.}
RLHF aligns a language model in two stages \citep{christiano2017deep}. In the first stage, a reward model $\widehat{r}$ is trained to predict human preferences under the Bradley--Terry model \citep{bradley1952rank} by maximizing the log-likelihood
\begin{align}
\label{eq:bt_reward}
\widehat{r} \in \argmax_{r \in \gR} \; \mathbb{E}_{(s_1, \tau^{w}, \tau^{l}) \sim \prefdata} \ls
\log \sigma \lp \sum_{h=1}^H r(s^w_h, a^w_h) - \sum_{h=1}^H r(s^l_h, a^l_h) \rp
\rs,
\end{align}
where $\prefdata = \{(s_1, \tau^{w}, \tau^{l})\}$ is a preference dataset in which $\tau^w$ and $\tau^l$ denote the preferred and dispreferred responses, respectively; $\gR = \{ r : r(s, a) \in [R_{\min}, R_{\max}], \, \forall (s, a) \in \gS \times \gA \}$ is the class of feasible bounded reward functions; and $\sigma(x) = 1/(1 + \exp(-x))$ is the sigmoid function. In the second stage, a policy is learned by solving the KL-regularized RL problem against the learned reward:
\begin{align}
\label{eq:rlhf_policy}
\max_{\pi \in \Pi} \; \mathbb{E}_{\tau \sim \pi} \ls \sum_{h=1}^{H} \widehat{r}(s_h, a_h) \rs - \beta \, \KL(\pi, \piref),
\end{align}
where $\piref$ is a fixed reference policy (typically the supervised fine-tuned model from which $\pi$ is initialized), $\KL(\pi, \piref) := \mathbb{E}_{\tau \sim \pi} \big[ \sum_{h=1}^H \KL\big(\pi(\cdot | s_h), \piref(\cdot | s_h)\big) \big]$ is the trajectory-level KL divergence, and $\beta > 0$ is a regularization coefficient controlling how far $\pi$ may deviate from $\piref$.
\\
\textbf{Direct Preference Optimization.}
As a single-stage method, DPO \citep{rafailov2023direct, rafailov2024r} bypasses explicit reward modeling and trains the policy directly on preference data by solving
\begin{align}
\label{eq:dpo}
\max_{\pi \in \Pi} \;
\mathbb{E}_{(s_1, \tau^w, \tau^l) \sim \prefdata}
\ls \log \sigma \lp
\beta \sum_{h=1}^H \log \frac{\pi(a^w_h \mid s^w_h)}{\piref(a^w_h \mid s^w_h)}
- \beta \sum_{h=1}^H \log \frac{\pi(a^l_h \mid s^l_h)}{\piref(a^l_h \mid s^l_h)}
\rp \rs.
\end{align}
Intuitively, this objective increases the likelihood of the preferred response relative to the dispreferred one, where each likelihood is measured relative to the reference policy $\piref$.

\vspace{-0.1cm}
\section{DPO Could Deviate from RLHF}
\label{sec:dpo_deviation}
\vspace{-0.1cm}

Although DPO is derived from the RLHF objective, several studies \citep{li2023policy, azar2024general, xu2024dpo} find that the policy it learns does not retain the desirable properties of the policy learned by RLHF. In this section, we first summarize the two empirical discrepancies between DPO and RLHF, and then put each on a rigorous theoretical footing, establishing that DPO is not equivalent to RLHF. The first discrepancy concerns the data used to train the policy.

\begin{AIbox}{Difference 1: No On-Policy Learning}
RLHF optimizes the policy on rollouts sampled from the policy itself. DPO, in contrast, learns only from the fixed responses in $\prefdata$ and never uses on-policy samples.
\end{AIbox}

Under this offline paradigm, DPO's learning signal comes entirely from the preference data, which makes it difficult for DPO to identify the good action at states beyond that data. We formalize this difference below by showing that RLHF can identify the optimal action at states not covered by the preference data, whereas DPO cannot.

\begin{prop}
\label{prop:no_on_policy_improvement}
  Suppose that $\pi^{\rlhf}$ is the RLHF policy learned by solving \cref{eq:rlhf_policy} and $\pi^{\dpo}$ is the DPO policy learned by solving \cref{eq:dpo}. There exists an MDP $\gM$ with a deterministic optimal policy $\pi^\star$, preference dataset $\prefdata$ and reference policy $\piref$ such that for a state $s$ uncovered by $\prefdata$,
  \begin{align*}
      & \pi^{\rlhf} (\pi^{\star} (s)|s) > \pi^{\rlhf} (a|s), \forall a \not= \pi^{\star} (s).
  \end{align*}
 In contrast, $\pi^{\dpo}$ exhibits an arbitrary distribution on such a state.   
\end{prop}
The proof of \cref{prop:no_on_policy_improvement} is presented in Appendix \ref{subsec:proof_of_prop_no_on_policy_improvement}. \cref{prop:no_on_policy_improvement} shows that DPO is not equivalent to RLHF: RLHF can identify the optimal action at states beyond the preference data, whereas DPO cannot. The reason is structural. Because RLHF optimizes the policy on on-policy rollouts, its training signal reaches every state the policy can visit, including those absent from $\prefdata$, where it can learn which actions are good based on the future value. DPO, by contrast, trains directly on $\prefdata$, so its training signal never extends beyond the support of that dataset. The lack of on-policy learning also has a side effect: \citet{ren2025learning, razin2025unintentional} show that it partly accounts for the \emph{squeezing effect}, a failure mode unique to DPO in which the probabilities of both the preferred and the dispreferred responses decrease during training.

The second difference concerns whether the training objective effectively controls how far the policy diverges from the reference policy.

\begin{AIbox}{Difference 2: Loss of Reference Regularization}
DPO's objective drives the policy toward a sharp policy that assigns probability one to the preferred response and zero to the dispreferred one, leaving its divergence from $\piref$ uncontrolled. RLHF, in contrast, keeps the policy close to $\piref$ effectively.
\end{AIbox}

Without this control, DPO tends to overfit the limited preference dataset and forget the broader knowledge encoded in the reference policy \citep{azar2024general}, which can result in an alignment tax. \cref{prop:dpo_uncontrolled_kl} formalizes this difference.

\begin{prop}
\label{prop:dpo_uncontrolled_kl}
Suppose that $\pi^{\rlhf}$ is the RLHF policy learned by solving \cref{eq:rlhf_policy} and $\pi^{\dpo}$ is the DPO policy learned by solving \cref{eq:dpo}. For any $C, \beta > 0$, there exists an MDP $\gM$, preference dataset $\prefdata$ and reference policy $\piref$ such that $\KL (\pi^{\dpo}, \piref) > C $. In contrast, for any MDP $\gM$, preference dataset $\prefdata$ and reference policy $\piref$, the RLHF policy satisfies that $\KL (\pi^{\rlhf}, \piref) \leq (H (\rmax - \rmin)) / \beta$.  
\end{prop}
The proof of \cref{prop:dpo_uncontrolled_kl} is presented in \cref{subsec:proof_of_prop_dpo_uncontrolled_kl}. \cref{prop:dpo_uncontrolled_kl} shows that the DPO policy $\pi^{\dpo}$ can drift arbitrarily far from $\piref$ in KL divergence no matter how $\beta$ is tuned, whereas $\pi^{\rlhf}$ always stays within a bound that tightens as $\beta$ grows.

Together, \cref{prop:no_on_policy_improvement,prop:dpo_uncontrolled_kl} establish that DPO is not equivalent to RLHF with respect to both on-policy learning and reference regularization. In the next section, we identify the root cause of this inequivalence and eliminate it, yielding a single-stage method that is provably equivalent to RLHF.

\vspace{-0.1cm}
\section{Value-Flow Direct Preference Optimization}
\label{sec:redpo}
\vspace{-0.1cm}

\cref{sec:dpo_deviation} established that DPO is not equivalent to RLHF. In this section, we first trace this inequivalence to a gap in DPO's derivation. Closing this gap yields Value-Flow Direct Preference Optimization (VfDPO), which we prove is equivalent to RLHF. Finally, we present a practical implementation of VfDPO and explain how it eliminates both differences between DPO and RLHF.

\vspace{-0.1cm}
\subsection{Pinpointing the Gap in DPO's Derivation}
\label{subsec:gap}
\vspace{-0.1cm}
Although DPO is derived from the RLHF objective, it is not equivalent to RLHF. We now trace where the two diverge by revisiting the derivation of DPO in its MDP formulation \citep{rafailov2024r}, which matches the RLHF setup. The derivation proceeds in two steps.

\textbf{Step I: Reward-to-Q correspondence.} \citet{rafailov2024r} observe that the optimal soft Q-function of the KL-regularized RL problem in \cref{eq:rlhf_policy} satisfies the soft Bellman optimality equation\footnote{See Appendix~\ref{sec:kl_regularized_rl} for details.}
\begin{align}
  \label{eq:reward_and_Q}
  Q^{\star}_{r_{\beta}}(s_h, a_h) = \underbrace{\widehat{r}(s_h, a_h) + \beta \log \piref(a_h | s_h)}_{:= r_{\beta}(s_h, a_h)} + V_{Q^{\star}_{r_{\beta}}}(s_{h+1}),
\end{align}
where $r_{\beta}$ is the augmented reward, $Q^{\star}_{r_{\beta}}$ is the optimal soft Q-function with respect to $r_{\beta}$, and $V_{Q^{\star}_{r_{\beta}}}(s) := \beta \log \sum_{a \in \gA} \exp\big(Q^{\star}_{r_{\beta}}(s, a)/\beta\big)$ is the corresponding optimal soft V-function. \cref{eq:reward_and_Q} thus establishes a one-to-one correspondence between reward functions and optimal soft Q-functions.

\textbf{Step II: Change of variables.} Building on \cref{eq:reward_and_Q}, \citet{rafailov2024r} substitute $r(s_h, a_h) = Q(s_h, a_h) - \beta \log \piref(a_h | s_h) - V_Q(s_{h+1})$ into \cref{eq:bt_reward}, which reparameterizes the reward-learning objective in terms of Q-functions:
\begin{align}
  \label{eq:reward_obj_Q}
  \max_{Q} \mathbb{E}_{(s_1, \tau^{w}, \tau^{l}) \sim \prefdata}\Bigg[ \log \sigma \Bigg( & \sum_{h=1}^H \big( Q(s^w_h, a^w_h) - \beta \log \piref(a^w_h | s^w_h) - V_Q(s^w_{h+1}) \big) \nonumber \\
  - & \sum_{h=1}^H \big( Q(s^l_h, a^l_h) - \beta \log \piref(a^l_h | s^l_h) - V_Q(s^l_{h+1}) \big) \Bigg) \Bigg].
\end{align}
The optimal policy of the KL-regularized RL problem is in turn the softmax of the optimal soft Q-function, i.e., $\pi_{Q^\star_{r_\beta}}(a_h|s_h) \propto \exp\big(Q^\star_{r_\beta}(s_h, a_h)/\beta\big)$, which is precisely how a LLM converts its logits into an output distribution. This correspondence motivates identifying the LLM's logits with the Q-function and its output distribution with the policy \citep{rafailov2024r, yuan2026trajectory}. Under this identification, the objective therefore reduces exactly to the DPO objective in \cref{eq:dpo}\footnote{Optimizing \cref{eq:DPO_obj_Q} over Q-functions is equivalent to optimizing \cref{eq:dpo} over policies, since a language model's output distribution is fully determined by its logits.}:
\begin{align}
  \label{eq:DPO_obj_Q}
  \max_{Q} \mathbb{E}_{(s_1, \tau^w, \tau^l) \sim \prefdata}
  \left[\log\sigma\left(
  \beta \sum_{h=1}^H \log\frac{\pi_Q(a^w_h | s^w_h)}{\piref(a^w_h | s^w_h)}
  - \beta \sum_{h=1}^H \log\frac{\pi_Q(a^l_h | s^l_h)}{\piref(a^l_h | s^l_h)}
  \right)\right].
\end{align}

We find that the issue lies precisely in the change of variables from $r$ to $Q$ in Step II. The original reward-learning objective in \cref{eq:bt_reward} is optimized over \emph{bounded} reward functions, which keeps the subsequent KL-regularized RL problem well posed. Once $r$ is replaced by $Q$, however, the Q-function in \cref{eq:DPO_obj_Q} ranges freely over all functions, and nothing constrains the induced reward $r_{Q} (s_h,a_h) := Q (s_h,a_h) - \beta \log (\piref(a_h | s_h)) - V_{Q} (s_{h+1})$ \citep{rafailov2024r} to remain bounded. It is exactly this loss of reward boundedness that breaks the equivalence between DPO and RLHF and gives rise to the two differences identified in \cref{sec:dpo_deviation}, as explained below.

\begin{rem}
  Reward boundedness is not a mere technicality. Without it, fitting the preference data in DPO drives the implicit reward toward $+\infty$ on preferred responses and $-\infty$ on dispreferred ones. This signal collapses the KL-regularized RL process into learning on the preference data alone: the policy neither maximizes the long-term reward globally through on-policy rollouts nor stays regularized toward the reference model, giving rise to Differences~1 and~2, respectively.
\end{rem}

\vspace{-0.1cm}
\subsection{Value-Flow DPO Based on Bellman Constraints}
\label{subsec:redpo}
\vspace{-0.1cm}

The diagnosis in \cref{subsec:gap} attributes the failure of DPO's derivation to a single omission: the change of variables drops the reward-boundedness constraint. Repairing the derivation therefore amounts to reinstating exactly this constraint, that is, restricting the optimization in \cref{eq:DPO_obj_Q} to Q-functions whose induced reward $r_Q$ remains bounded. This yields the following method, which we call \emph{Value-Flow Direct Preference Optimization} (VfDPO), after the value flow induced by its constraint (see the remarks below):
\begin{equation}
\label{eq:redpo}
\begin{split}
  \max_{Q} \; & \mathbb{E}_{(s_1, \tau^w, \tau^l) \sim \prefdata}
  \left[\log\sigma\left(
  \beta \sum_{h=1}^H \log\frac{\pi_Q(a^w_h | s^w_h)}{\piref(a^w_h | s^w_h)}
  - \beta \sum_{h=1}^H \log\frac{\pi_Q(a^l_h | s^l_h)}{\piref(a^l_h | s^l_h)}
  \right)\right] \\
  \text{s.t.} \; & Q(s_h, a_h) - \beta \log \piref(a_h | s_h) - V_Q(s_{h+1}) \in [\rmin, \rmax], \quad \forall (s_h, a_h) \in \gS \times \gA.
\end{split}
\end{equation}
Since $Q$ corresponds to the logits of a language model, this constraint imposes reward boundedness directly on the model's logits. We call it the \emph{Bellman constraint}, as it is an inequality analogue of the Bellman equation. The following remarks elaborate on its role.

\begin{rem}
  The Bellman constraint is what allows VfDPO to carry out KL-regularized RL through dynamic programming \citep{bertsekas1996neuro}. This becomes explicit after rearranging it as
  \begin{align*}
    Q(s_h, a_h) \in \Big[ \beta \log \piref(a_h | s_h) + V_Q(s_{h+1}) + \rmin, \; \beta \log \piref(a_h | s_h) + V_Q(s_{h+1}) + \rmax \Big].
  \end{align*}
  The constraint thus propagates two quantities into the current Q-value: the Q-value of the successor state and the reference log-probability. We refer to this propagation as the \emph{value flow}, from which VfDPO takes its name. Propagating the successor value realizes the dynamic-programming mechanism that globally maximizes the long-term reward, eliminating Difference~1. Propagating the reference log-probability anchors the Q-function to $\piref$, so that the induced softmax policy stays close to it, eliminating Difference~2.
\end{rem}

\begin{rem}
  VfDPO admits a natural division of labor: the objective learns the implicit reward, while the Bellman constraint carries out the resulting KL-regularized RL. Unlike RLHF, which performs these two roles in separate stages, VfDPO fulfills both within a single training formulation. This division also explains why the Bellman constraint is an inequality rather than an equality like the Bellman equation: since the implicit reward is unknown and learned during training, the inequality leaves the Q-function room to be shaped by the objective within the admissible range.
\end{rem}

We prove that VfDPO is equivalent to RLHF and consequently inherits its KL-divergence bound.

\begin{thm}
  \label{thm:equivalence}
  Suppose that $\widehat{Q}$ is the Q-function learned by VfDPO by solving \cref{eq:redpo} and $\pi_{\widehat{Q}}$ is the corresponding softmax policy. Then the following hold:
  \begin{enumerate}[(\alph*)]
    \item Equivalence to RLHF: $\pi_{\widehat{Q}}$ is the optimal solution to the RLHF problem in \cref{eq:rlhf_policy}.
    \item Bounded KL divergence: $\pi_{\widehat{Q}}$ satisfies $\KL(\pi_{\widehat{Q}}, \piref) \leq H (\rmax - \rmin) / \beta$.
  \end{enumerate}
\end{thm}

The proof of \cref{thm:equivalence} is presented in \cref{subsec:Proof-of-thm:equivalence}. In sharp contrast to \cref{prop:no_on_policy_improvement,prop:dpo_uncontrolled_kl}, which establish that DPO is not equivalent to RLHF, VfDPO, obtained by enforcing the Bellman constraint, is equivalent to RLHF. As a consequence, VfDPO inherits exactly the same KL-divergence bound established for RLHF in \cref{prop:dpo_uncontrolled_kl}. Unlike DPO, VfDPO thus keeps the learned policy provably close to $\piref$, which alleviates the forgetting of knowledge encoded in the reference model. To our knowledge, VfDPO is the first single-stage preference optimization method that is provably equivalent to RLHF.

\begin{rem}
  \citet{shi2026understanding, swamy2026all} prove that DPO and RLHF are equivalent under the idealized condition that the reward class of RLHF and the policy class of DPO are isomorphic. However, we find that this condition does not hold in general: RLHF optimizes over feasible bounded rewards, whereas the policy class of DPO, represented by unconstrained Q-functions, induces implicit rewards that may be arbitrarily large. Our analysis further reveals that the Bellman constraint is precisely what restores this isomorphism, establishing a one-to-one correspondence between bounded rewards and the Q-functions admissible in VfDPO.
\end{rem}

\vspace{-0.1cm}
\subsection{Practical Implementation}
\label{subsec:implementation}
\vspace{-0.1cm}

Having established the theoretical formulation of VfDPO and its equivalence to RLHF, we now turn to a practical implementation for LLM training. We enforce the Bellman constraint in \cref{eq:redpo} through a squared-error penalty that carries out backward dynamic programming: it pulls $Q(s_h, a_h)$ toward the Bellman target $\beta \log \piref(a_h | s_h) + V_Q(s_{h+1})$, thereby keeping the induced reward $r_Q(s_h, a_h)$ bounded. Crucially, this penalty is evaluated on \emph{on-policy rollouts} freshly sampled from the current policy $\pi_{Q_\theta}$, so that the training signal extends to states beyond the preference dataset. Combining this penalty with the preference objective in \cref{eq:redpo} yields the following training objective:
\begin{align}
\label{eq:loss_redpo}
  \gL_{\text{VfDPO}}(\theta) := {} & \mathbb{E}_{(s_1, \tau^w, \tau^l) \sim \prefdata}
  \left[\log\sigma\left(
  \beta \sum_{h=1}^H \log\frac{\pi_{Q_\theta}(a^w_h | s^w_h)}{\piref(a^w_h | s^w_h)}
  - \beta \sum_{h=1}^H \log\frac{\pi_{Q_\theta}(a^l_h | s^l_h)}{\piref(a^l_h | s^l_h)}
  \right)\right] \nonumber \\
  & - \alpha \, \mathbb{E}_{\tau \sim \gD^{\text{on}}} \ls \sum_{h=1}^H \Big( Q_{\theta}(s_h, a_h) - \beta \log \piref(a_h | s_h) - \mathrm{SG}\big(V_{Q_{\theta}}(s_{h+1})\big) \Big)^2 \rs.
\end{align}
Here $\theta$ denotes the parameters of the LLM, $Q_{\theta}$ denotes its logits, $\gD^{\text{on}}$ denotes the on-policy rollouts generated by $\pi_{Q_\theta}$, and $\alpha > 0$ controls the strength of the penalty. The penalty takes the form of a temporal-difference (TD) objective \citep{sutton1988learning} with TD target $\beta \log \piref(a_h | s_h) + \mathrm{SG}\big(V_{Q_{\theta}}(s_{h+1})\big)$, where $\mathrm{SG}$ denotes the stop-gradient operator. We train the LLM by maximizing $\gL_{\text{VfDPO}}(\theta)$ with standard gradient-based optimization, as outlined in \cref{algo:main}.

\begin{algorithm}[htbp]
  \caption{Value-Flow Direct Preference Optimization (VfDPO)}
  \label{algo:main}
  \begin{algorithmic}[1]
  \REQUIRE Preference dataset $\prefdata = \{(s_1, \tau^w, \tau^l)\}$, reference policy $\piref$, regularization coefficient $\beta$, penalty coefficient $\alpha$, learning rate $\eta$, number of iterations $K$
  \FOR{$k = 1, \ldots, K$}
    \STATE Sample a mini-batch of preference data $\{(s_1, \tau^w, \tau^l)\}$ from $\prefdata$
    \STATE Generate on-policy rollouts $\gD^{\text{on}}$ by running $\pi_{Q_\theta}$ on the prompts in the mini-batch
    \STATE Compute $\gL_{\text{VfDPO}}(\theta)$ in \cref{eq:loss_redpo} using the mini-batch and $\gD^{\text{on}}$
    \STATE Update $\theta \leftarrow \theta + \eta \nabla_{\theta} \gL_{\text{VfDPO}}(\theta)$
  \ENDFOR
  \end{algorithmic}
\end{algorithm}

\textbf{The value flow mechanism.} We close this subsection by explaining how VfDPO eliminates the two differences between DPO and RLHF identified in \cref{sec:dpo_deviation}. The key is the value flow introduced in \cref{subsec:redpo}, in which both the value of the successor state and the reference log-probability propagate into the current Q-value; the TD penalty realizes this flow on on-policy rollouts. The preference term in \cref{eq:loss_redpo} serves as the source of this flow: it raises the Q-values along preferred responses and lowers those along dispreferred ones. The penalty term then propagates these values along on-policy rollouts, serving two purposes. First, if generating a token $a_h$ leads to a successor state $s_{h+1}$ with a high value, the penalty raises the Q-value of $a_h$ accordingly. Through this dynamic-programming propagation, the preference signal reaches states beyond the preference data, enabling on-policy learning and eliminating Difference~1. Second, if $\piref$ assigns a high probability to $a_h$, the penalty likewise raises the Q-value of $a_h$, anchoring $Q_\theta$ to $\piref$ throughout training. The induced softmax policy therefore stays close to $\piref$, eliminating Difference~2.

\vspace{-0.1cm}
\section{Related Work}
\vspace{-0.1cm}

\textbf{Reinforcement learning from human feedback.} RLHF \citep{christiano2017deep} aligns a language model through a two-stage pipeline. Early RLHF systems \citep{ouyang2022training, bai2022training, bai2022constitutional} rely on Proximal Policy Optimization (PPO) \citep{schulman2017proximal}, which requires training an additional critic model and thus adds substantial complexity. To avoid this overhead, \citet{li2024remax} propose ReMax, a critic-free method that applies REINFORCE \citep{williams1992simple} with a greedy-decoding reward baseline. Other critic-free methods include RLOO \citep{ahmadian2024back}, GRPO \citep{shao2024deepseekmath}, and REINFORCE++ \citep{hu2025reinforce++}. These methods simplify the RL stage but retain RLHF's two-stage pipeline. In contrast, VfDPO is a single-stage method that is provably equivalent to RLHF: through its value flow mechanism, it learns from on-policy rollouts while remaining close to the reference policy, without training a separate reward model.

\textbf{Direct preference optimization.} DPO \citep{rafailov2023direct, rafailov2024r} merges the two stages of RLHF into one. Although DPO is derived from the RLHF objective, a theoretical understanding of how the two methods relate remains limited, and only recent works have begun to examine it. \citet{shi2026understanding, swamy2026all} prove that DPO and RLHF are equivalent under the idealized condition that the reward class of RLHF and the policy class of DPO are isomorphic. \citet{swamy2026all} further attribute the practical value of RLHF to other factors, such as the gap between generation and verification. Both works, however, take the isomorphism condition as given. In contrast, we show that this condition does not hold in general for DPO, since its implicit rewards may be unbounded, and identify the Bellman constraint as the key to enforcing it. This insight leads to VfDPO, a single-stage method that is provably equivalent to RLHF. Another related work is \citep{hejna2023inverse}, which introduces regularization on the implicit rewards to address the well-known reward ambiguity issue \citep{ng1999policy}. Unlike their approach, our Bellman constraints are motivated by and theoretically justified through the equivalence between direct preference optimization and RLHF.

\textbf{The change-of-variables technique.} The change-of-variables technique studied in this paper originated in imitation learning (IL) \citep{osa2018survey}, which learns from expert demonstrations. In that setting, it converts an adversarial method, which trains a reward and a policy against each other, into a non-adversarial one \citep{Kostrikov20value_dice, garg2021iq-learn, xu2026nonadversarial}. Notably, \citet{xu2026nonadversarial} show that preserving the original constraint under the change of variables is crucial for resolving the well-known compounding-error issue in IL We instead study this technique in the setting of learning from preferences, and find that preserving the original reward-boundedness constraint under the change of variables is crucial for maintaining equivalence with RLHF.

\vspace{-0.1cm}
\section{Experiments}
\label{sec:experiments}
\vspace{-0.1cm}

In this section, we empirically validate our theoretical claims by examining three aspects of VfDPO: (i) its alignment performance compared with DPO and its variants as well as RLHF methods; (ii) its ability to control the KL divergence from the reference model, as predicted by \cref{thm:equivalence}, and thereby mitigate forgetting; and (iii) the role of on-policy learning in mitigating the squeezing effect. We briefly describe the experimental setup below and defer details to Appendix~\ref{sec:experimental_details}.

\textbf{Setup.} We fine-tune two instruction-tuned models, \texttt{meta-llama/Llama-3.2-3B-Instruct} and \texttt{Qwen/Qwen2.5-7B-Instruct}. Each checkpoint serves both as the SFT model from which the policy is initialized and as the reference policy for methods that require one. Following SimPO \citep{meng2024simpo}, we construct a preference dataset for each model from the prompts in the binarized UltraFeedback dataset. This dataset remains fixed during training; VfDPO additionally generates on-policy rollouts to evaluate the TD penalty that enforces the Bellman constraint.

\textbf{Baselines.} We compare VfDPO with two categories of baselines: DPO and its variants, including IPO \citep{azar2024general}, SimPO \citep{meng2024simpo}, and ORPO \citep{hong2024orpo}; and RLHF methods, implemented with PPO \citep{schulman2017proximal} and GRPO \citep{shao2024deepseekmath}.

\vspace{-0.1cm}
\subsection{Main Results}
\vspace{-0.1cm}

\vspace{-0.1cm}
\begin{table}[htbp]
\centering
\resizebox{\textwidth}{!}{%
\begin{tabular}{@{}l*{10}{c}@{}}
\toprule
\multirow{3}{*}{Method}
& \multicolumn{5}{c}{Llama3.2-3B-Instruct}
& \multicolumn{5}{c}{Qwen2.5-7B-Instruct} \\
\cmidrule(lr){2-6} \cmidrule(lr){7-11}
& \multicolumn{3}{c}{AlpacaEval 2}
& \multicolumn{2}{c}{Arena-Hard}
& \multicolumn{3}{c}{AlpacaEval 2}
& \multicolumn{2}{c}{Arena-Hard} \\
\cmidrule(lr){2-4} \cmidrule(lr){5-6}
\cmidrule(lr){7-9} \cmidrule(lr){10-11}
& WR(\%) & LC(\%) & Len. & WR(\%) & SC(\%)
& WR(\%) & LC(\%) & Len. & WR(\%) & SC(\%) \\
\midrule
SFT
& 21.80 & 21.61 & 2002 & 9.9 & 11.4
& 35.57 & 38.55 & 1933 & 46.8 & 40.8 \\
IPO
& 25.03 & 24.87 & 2067 & 11.7 & 13.3
& 42.36 & 42.72 & 2036 & 52.1 & 47.0 \\
SimPO
& 24.78 & 24.94 & 1966 & 12.7 & 14.3
& 36.77 & 39.36 & 1950 & 46.9 & 41.4 \\
ORPO
& 22.24 & 22.29 & 1970 & 13.4 & \textbf{15.0}
& 37.02 & 40.25 & 1926 & 47.8 & 43.5 \\
DPO
& 25.59 & 24.63 & 3361 & 12.6 & 13.9
& 46.52 & 41.31 & 2477 & 55.3 & 48.2 \\
\midrule
VfDPO
& \textbf{28.76} & \textbf{28.35} & 2251 & \textbf{13.8} & 14.4
& 50.62 & \textbf{48.44} & 2188 & \textbf{60.2} & \textbf{54.5} \\
\midrule
GRPO
& 23.42 & 27.20 & 1803 & 13.7 & 14.7
& 48.82 & 43.74 & 2271 & 52.9 & 42.2 \\
PPO
& 23.17 & 27.93 & 1775 & 11.5 & 14.3
& \textbf{51.18} & 47.67 & 2205 & 50.5 & 38.4 \\
\bottomrule
\end{tabular}%
}
\caption{Preference benchmark results. On AlpacaEval~2, we report the win rate (WR), length-controlled win rate (LC), and average response length (Len.). On Arena-Hard, we report the win rate (WR) and style-controlled win rate (SC). The best result in each column (excluding Len.) is in bold. VfDPO achieves the best result in six of the eight win-rate metrics.
}
\label{tab:main_results}
\end{table}
\vspace{-0.1cm}

\cref{tab:main_results} reports the results on AlpacaEval~2 and Arena-Hard. On both models, VfDPO outperforms DPO and its variants on all metrics except one, where it slightly trails ORPO. The gains over DPO are consistent and grow on the stronger model: on Llama3.2-3B-Instruct, VfDPO improves the AlpacaEval~2 LC win rate by 3.72 points (a 15.1\% relative improvement); on Qwen2.5-7B-Instruct, it improves the LC win rate by 7.13 points (17.3\%) and the Arena-Hard SC win rate by 6.3 points (13.1\%). These gains support the empirical effectiveness of VfDPO, which combines preference optimization with a TD penalty evaluated on on-policy rollouts.

Moreover, VfDPO outperforms the RLHF methods PPO and GRPO on six of the eight metrics and remains close on the other two. This suggests that VfDPO retains the benefits of RLHF while avoiding the instability of a separate reward-modeling stage.

\vspace{-0.1cm}
\subsection{Controlling KL Divergence and Mitigating Forgetting}
\vspace{-0.1cm}

\begin{wrapfigure}[17]{r}{0.39\linewidth}
\begin{center}
\vspace{-0.5cm}
\includegraphics[width=0.9\linewidth]{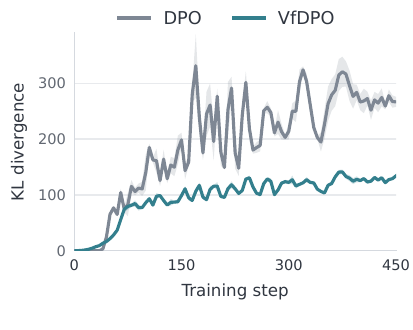}
\vspace{-0.1cm}
\caption{KL divergence between the policy and the reference model during training. The KL divergence of DPO keeps growing, whereas that of VfDPO stabilizes at a much lower level.}
\label{fig:kl}
\end{center}
\end{wrapfigure}

We next examine whether VfDPO effectively controls the KL divergence from the reference model, as predicted by \cref{thm:equivalence}(b). As shown in \cref{fig:kl}, the KL divergence of DPO keeps growing and fluctuates sharply, peaking above 300, whereas that of VfDPO quickly stabilizes at around 125 and remains there for the rest of training. This contrast mirrors our theory. Consistent with \cref{prop:dpo_uncontrolled_kl}, the DPO policy drifts far from the reference policy. In VfDPO, by contrast, the Bellman constraint continually propagates the reference log-probability into the Q-values, anchoring the policy to the reference model and keeping its KL divergence under control.

\begin{figure}[htbp]
    \centering
    \includegraphics[width=\linewidth]{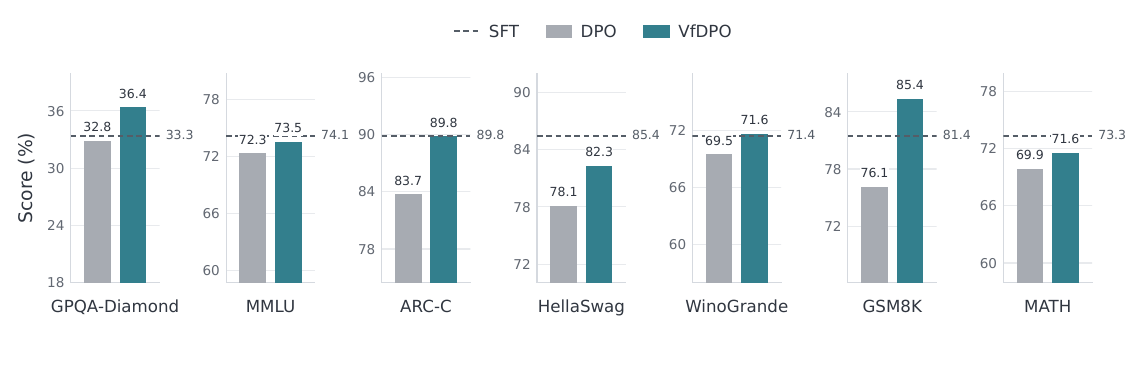}
    \caption{Performance on general-capability benchmarks after alignment. DPO falls 3.76 points below the reference model on average, whereas VfDPO exceeds it by 0.27 points, eliminating the alignment tax.}
    \label{fig:general}
\end{figure}

The lower KL divergence observed for VfDPO translates directly into less forgetting and a lower alignment tax. We evaluate general capabilities on seven benchmarks: GPQA Diamond, MMLU, ARC-C, HellaSwag, WinoGrande, GSM8K, and MATH. As shown in \cref{fig:general}, DPO underperforms the reference model on all seven benchmarks. VfDPO outperforms DPO on every benchmark and stays close to the reference model: it preserves performance on ARC-C and WinoGrande, and even improves over the reference model on GPQA Diamond and GSM8K. Averaged over the seven benchmarks, \textbf{VfDPO effectively eliminates the alignment tax}, with a 0.27-point increase for VfDPO compared with a 3.76-point drop for DPO.   

\vspace{-0.1cm}
\vspace{-0.1cm}

\vspace{-0.1cm}
\subsection{Mitigating the Squeezing Effect with On-Policy Rollouts}
\vspace{-0.1cm}

\begin{figure}[htbp]
    \centering
    \includegraphics[width=0.8\linewidth]{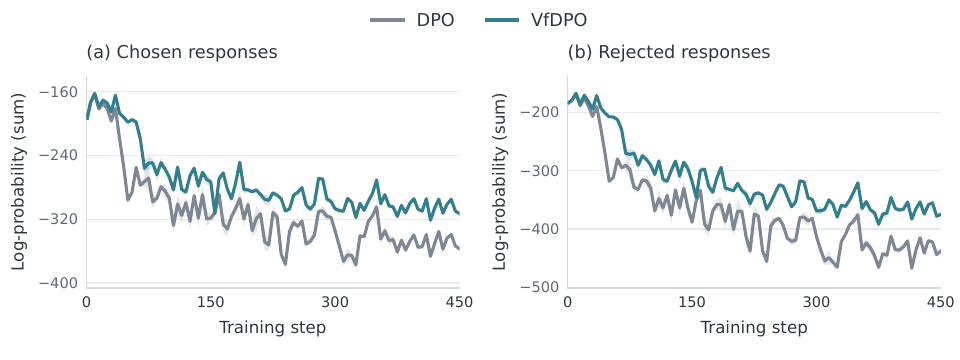}
    \caption{
    Summed log-probabilities of (a) chosen and (b) rejected responses in the preference dataset during training. VfDPO substantially slows the decline in both, mitigating the squeezing effect observed in DPO. 
    }
    \label{fig:squeezing_effect}
\end{figure}

Finally, \cref{fig:squeezing_effect} tracks the summed log-probabilities of the chosen and rejected responses during training. DPO exhibits a pronounced squeezing effect: the log-probabilities of both chosen and rejected responses drop sharply early in training and continue to decline thereafter. VfDPO substantially slows this decline, keeping the log-probability of the chosen responses markedly higher than that of DPO throughout training. This confirms that, through the value flow, the on-policy rollouts in VfDPO provide training signal beyond the fixed preference dataset, thereby counteracting the squeezing effect caused by DPO's offline training.

\vspace{-0.1cm}
\vspace{-0.1cm}

\vspace{-0.1cm}
\section{Conclusion}
\vspace{-0.1cm}

In this paper, we revisit the relationship between DPO and RLHF from a theoretical perspective. We prove that DPO is not equivalent to RLHF: it cannot learn beyond the preference data through on-policy learning, and it leaves its KL divergence from the reference policy uncontrolled. We trace both discrepancies to a single gap in DPO's derivation, namely the Bellman constraint dropped by the change of variables from rewards to Q-functions. Reinstating this constraint yields VfDPO, a single-stage method that is provably equivalent to RLHF and thus inherits its KL-divergence guarantee. Through a value flow mechanism, VfDPO learns from on-policy rollouts while remaining anchored to the reference model. Experiments on LLM alignment confirm that VfDPO outperforms DPO and its variants, remains competitive with RLHF methods, better controls KL divergence, mitigates forgetting, and alleviates the squeezing effect. We hope this work offers a principled foundation for designing single-stage preference optimization methods that retain the guarantees of RLHF.

\newpage

\bibliography{reference}
\bibliographystyle{plainnat}

\newpage

\appendix

\section{KL-Regularized Reinforcement Learning}
\label{sec:kl_regularized_rl}

This section reviews the KL-regularized RL problem that underlies both RLHF and the MDP derivation of DPO \citep{rafailov2024r}. We show that this problem is equivalent to maximum-entropy RL with an augmented reward, define the soft value functions and the soft Bellman optimality equation, and characterize the resulting optimal policy.

Throughout, we fix the MDP $\gM$ introduced in \cref{sec:preliminaries}, a coefficient $\beta > 0$, and a reference policy $\piref$. We denote by $\gS_h$ the set of states at step $h$ and adopt the convention that any function evaluated at a terminal state $s_{H+1}$ equals zero. Given a prompt $s_1$, we write $\expect_{\tau \sim \pi}[\,\cdot \mid s_1]$ for the expectation over the response $\tau = (a_1, \ldots, a_H)$ generated by $\pi$.

\textbf{KL-regularized RL as maximum-entropy RL.} KL-regularized RL solves
\begin{align}
\label{eq:kl_rl}
  \max_{\pi \in \Pi} \; J_{\beta}(\pi) := \expect_{\tau \sim \pi}\ls \sum_{h=1}^H \widehat{r}(s_h, a_h) \rs - \beta \KL(\pi, \piref).
\end{align}
Since $\KL(\pi(\cdot|s), \piref(\cdot|s)) = -\sum_{a \in \gA} \pi(a|s) \log \piref(a|s) - \gH(\pi(\cdot|s))$, where $\gH(p) := -\sum_{a \in \gA} p(a) \log p(a)$ denotes the Shannon entropy, the objective can be rewritten as
\begin{align}
\label{eq:maxent_rl}
  J_{\beta}(\pi) = \expect_{\tau \sim \pi}\ls \sum_{h=1}^H \Big( r_{\beta}(s_h, a_h) + \beta \gH\big(\pi(\cdot|s_h)\big) \Big) \rs,
\end{align}
where $r_{\beta}(s,a) := \widehat{r}(s,a) + \beta \log \piref(a|s)$. Hence, KL-regularized RL with reward $\widehat{r}$ is exactly maximum-entropy RL with the \emph{augmented reward} $r_{\beta}$ and temperature $\beta$.

\textbf{Soft value functions and the soft Bellman optimality equation.} Building on this connection, we now introduce the soft value functions and the soft Bellman optimality equation.
\begin{defn}[Soft V-function and softmax policy]
\label{def:soft_v}
For any Q-function $Q: \bigcup_{h=1}^H \gS_h \times \gA \to \mathbb{R}$, its soft V-function and softmax policy are defined as
\begin{align*}
  & V_Q(s) := \beta \log \Big( \sum_{a \in \gA} \exp\big(Q(s,a)/\beta\big) \Big) = \beta \lse(Q/\beta)(s), \\
  & \pi_Q(a|s) := \frac{\exp\big(Q(s,a)/\beta\big)}{\sum_{a' \in \gA} \exp\big(Q(s,a')/\beta\big)},
\end{align*}
with $V_Q(s_{H+1}) := 0$.
\end{defn}
\begin{defn}[Optimal soft Q- and V-functions]
\label{def:soft_q}
Given a reward $\widehat{r}$, the optimal soft Q-function $Q^{\star}_{r_{\beta}}$ is defined by backward induction over $h = H, H-1, \ldots, 1$ through the \emph{soft Bellman optimality equation}
\begin{align}
\label{eq:soft_bellman_app}
  Q^{\star}_{r_{\beta}}(s_h, a_h) = r_{\beta}(s_h, a_h) + V_{Q^{\star}_{r_{\beta}}}(s_{h+1})
  = \widehat{r}(s_h, a_h) + \beta \log \piref(a_h|s_h) + V_{Q^{\star}_{r_{\beta}}}(s_{h+1}),
\end{align}
where $s_{h+1} = s_h \oplus a_h$ and $V_{Q^{\star}_{r_{\beta}}}(s_{H+1}) = 0$. We call $V_{Q^{\star}_{r_{\beta}}}$ the optimal soft V-function.
\end{defn}
A standard result in maximum-entropy RL is that the softmax policy induced by $Q^{\star}_{r_{\beta}}$ is the unique optimal solution to \cref{eq:maxent_rl}. By the equivalence established above, it is therefore also the unique optimal solution to the KL-regularized RL problem in \cref{eq:kl_rl}:
\begin{align*}
  \pi_{Q^{\star}_{r_{\beta}}}
  &= \argmax_{\pi \in \Pi} \expect_{\tau \sim \pi}\ls \sum_{h=1}^H \Big( r_{\beta}(s_h, a_h) + \beta \gH\big(\pi(\cdot|s_h)\big) \Big) \rs
  \\
  &= \argmax_{\pi \in \Pi} \expect_{\tau \sim \pi}\ls \sum_{h=1}^H \widehat{r}(s_h, a_h) \rs - \beta \KL(\pi, \piref).
\end{align*}

\textbf{Implicit reward as a shaping reward.} In the token-level MDP, the implicit reward induced by the Q-function is formulated as
\begin{align*}
    r_{Q} (s_h,a_h) := Q (s_h,a_h) - \beta \log (\piref(a_h | s_h)) - V_{Q} (s_{h+1}).
\end{align*}
This reward is closely related to the well-known log-probability reward $\beta \log ( \pi_Q(a|s) / \piref(a|s) )$ in \citep{rafailov2023direct}. Specifically, since $\pi_Q(a|s) = \exp\big(Q(s,a)/\beta\big) / (\sum_{a' \in \gA} \exp\big(Q(s,a')/\beta\big))$, we have that
\begin{align*}
  r_Q(s_h, a_h) &= Q(s_h, a_h) - \beta \log \piref(a_h|s_h) - V_Q(s_{h+1})
  \\
  &= \beta \log \frac{\pi_Q(a_h|s_h)}{\piref(a_h|s_h)} + V_Q(s_h) - V_Q(s_{h+1}).
\end{align*}
That is, $r_Q$ is a potential-based shaping \citep{ng1999policy} of the log-probability reward with the potential function $-V_Q (\cdot)$. Summing over a response, the potential terms telescope to $V_Q(s_1)$, which cancels between the two responses sharing the same prompt. This is also why the change of variables in \cref{subsec:gap} recovers exactly the DPO objective.

\section{Proof of Results in Section \ref{sec:dpo_deviation}}
\label{sec:proof_of_results_in_section_dpo_deviation}

\subsection{Proof of Proposition \ref{prop:no_on_policy_improvement}}
\label{subsec:proof_of_prop_no_on_policy_improvement}

\begin{proof}

\begin{figure}[htbp]
  \centering
  \includegraphics[width=0.5\textwidth]{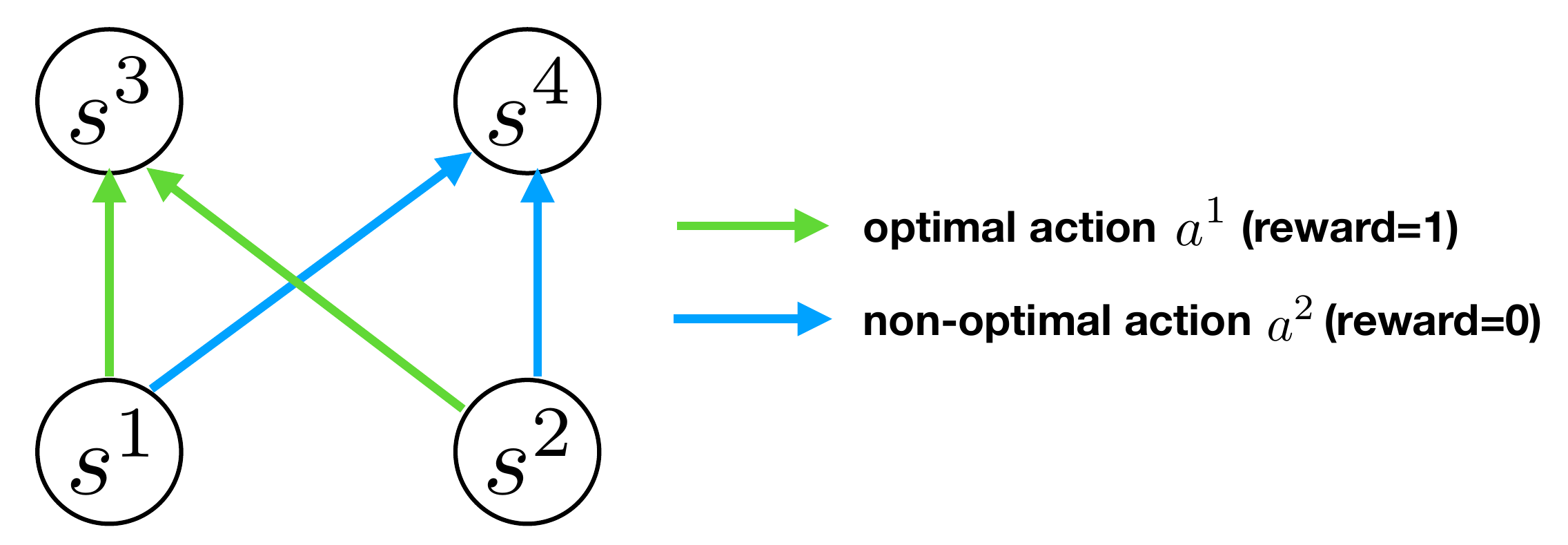}
  \caption{An MDP example corresponding to Proposition \ref{prop:no_on_policy_improvement}. The arrow denote the corresponding transition.}
  \label{fig:mdp_example}
\end{figure}
Here we leverage a minimal instance to demonstrate that RLHF can identify the optimal action at states beyond the preference dataset while DPO cannot. The MDP instance is shown in \cref{fig:mdp_example}. In this MDP, there are four states $\gS = \{s^1, s^2, s^3, s^4 \}$ and two actions $\gA = \{a^1, a^2 \}$. The horizon $H=2$. Taking the optimal action $a^1$ from either $s^1$ or $s^2$ transitions to $s^3$ and yields reward $1$, whereas taking the non-optimal action $a^2$ from either state transitions to $s^4$ and yields reward $0$. The preference dataset $\prefdata$ consists of the single comparison $(s^1,a^1, s^3, a^1) \succ (s^1,a^2, s^4, a^1)$ generated at $s^1$, so the state $s^2$ is uncovered by $\prefdata$. We consider that the reference policy plays a uniform distribution at each state, i.e., $\piref (a^1|s) = \piref (a^2|s) = 1/2, \forall s \in \gS$. In the following part, we characterize the RLHF policy $\pi^{\rlhf}$ and DPO policy $\pi^{\dpo}$ at the uncovered state $s^2$.

To analyze the RLHF policy, we first analyze the reward function learned by \cref{eq:bt_reward}. In particular, the reward objective can be formulated as follows.
\begin{align*}
  \widehat{r} \in \argmax_{r \in \gR} \; \log \lp \sigmoid \lp r (s^1, a^1) + r (s^3, a^1) - r (s^1, a^2) - r (s^4, a^1)   \rp \rp.
\end{align*}
It is direct to derive the closed-form solution of the above optimization problem.
\begin{align*}
  \widehat{r} (s^1, a^1) = \rmax, \widehat{r} (s^3, a^1) = \rmax, \widehat{r} (s^1, a^2) = \rmin, \widehat{r} (s^4, a^1) = \rmin. 
\end{align*}
The objective in \cref{eq:bt_reward} only involves the state-action pairs visited by the two compared trajectories. Therefore, it is invariant to the reward values at the uncovered pairs $(s^2, a^1), (s^2, a^2), (s^3, a^2)$ and $(s^4, a^2)$, whose reward values are specified as the initial value. For concreteness, we assume that they share a common initial value $C \in [\rmin, \rmax]$.
\begin{align*}
  \widehat{r} (s^2, a^1) = \widehat{r} (s^2, a^2) = \widehat{r} (s^3, a^2) = \widehat{r} (s^4, a^2) = C.
\end{align*}
Then we analyze the RLHF policy learned by $\widehat{r}$.
\begin{align*}
    \pi^{\rlhf} \in \argmax_{\pi \in \Pi} \mathbb{E}_{\tau \sim \pi} \left[\sum_{h=1}^{H} \left( \widehat{r} (s_h,a_h) - \beta\KL \left(\pi(\cdot| s_h),\piref(\cdot| s_h)\right) \right) \right].
\end{align*}
The above KL-regularized RL objective can be re-formulated as the following maximum entropy RL objective with reward $r_{\beta} (s, a) := \widehat{r} (s, a) + \beta \log (\piref (a|s))$.
\begin{align*}
  &\quad \mathbb{E}_{\tau \sim \pi} \left[\sum_{h=1}^{H} \left( \widehat{r} (s_h,a_h) - \beta\KL \left(\pi(\cdot| s_h),\piref(\cdot| s_h)\right) \right) \right]
  \\
  &= \mathbb{E}_{\tau \sim \pi} \left[\sum_{h=1}^{H} \left( \underbrace{\widehat{r} (s_h,a_h) + \beta \log (\piref (a_h|s_h))}_{:= r_{\beta} (s_h, a_h)} + \beta \gH ( \pi (\cdot|s_h)  )    \right) \right]. 
\end{align*}
Thus we turn to analyze the optimal policy of this equivalent maximum entropy RL objective. Its soft optimal Q-function satisfies the soft Bellman optimality equation
\begin{align}
\label{eq:soft_bellman_proof}
  Q^{\star}_{r_{\beta}} (s_h, a_h) = r_{\beta} (s_h, a_h) + V_{Q^{\star}_{r_{\beta}}} (s_{h+1}) = \widehat{r} (s_h, a_h) + \beta \log \lp \piref (a_h|s_h) \rp + V_{Q^{\star}_{r_{\beta}}} (s_{h+1}),
\end{align}
where $V_{Q} (s_h) = \beta \lse (Q / \beta) (s_h) = \beta \log \lp \sum_{a^\prime \in \gA} \exp \lp Q (s_h, a^\prime) / \beta \rp \rp$ and $V_{Q} (s_{H+1}) = 0$. The induced optimal policy is the softmax policy with respect to $Q^{\star}_{r_{\beta}} / \beta$.
\begin{align}
\label{eq:soft_optimal_policy_proof}
  \pi^{\rlhf} (a_h|s_h) = \frac{\exp \lp Q^{\star}_{r_{\beta}} (s_h, a_h) / \beta \rp}{\sum_{a^\prime \in \gA} \exp \lp Q^{\star}_{r_{\beta}} (s_h, a^\prime) / \beta \rp}.
\end{align}
First, we can calculate the soft optimal Q-function at states $s^3$ and $s^4$. Since the trajectory ends after step $H=2$, the future value term in \cref{eq:soft_bellman_proof} vanishes.
\begin{align*}
  Q^{\star}_{r_{\beta}} (s^3, a^1) &= \widehat{r} (s^3, a^1) + \beta \log \lp \piref (a^1|s^3) \rp = \rmax - \beta \log (2),
  \\
  Q^{\star}_{r_{\beta}} (s^3, a^2) &= \widehat{r} (s^3, a^2) + \beta \log \lp \piref (a^2|s^3) \rp = C - \beta \log (2),
  \\
  Q^{\star}_{r_{\beta}} (s^4, a^1) &= \widehat{r} (s^4, a^1) + \beta \log \lp \piref (a^1|s^4) \rp = \rmin - \beta \log (2),
  \\
  Q^{\star}_{r_{\beta}} (s^4, a^2) &= \widehat{r} (s^4, a^2) + \beta \log \lp \piref (a^2|s^4) \rp = C - \beta \log (2).
\end{align*}
Taking the log-sum-exp over actions yields the corresponding soft V-functions.
\begin{align*}
  V_{Q^{\star}_{r_{\beta}}} (s^3) &= \beta \log \lp \exp \lp \frac{\rmax}{\beta} - \log (2) \rp + \exp \lp \frac{C}{\beta} - \log (2) \rp \rp,
  \\
  V_{Q^{\star}_{r_{\beta}}} (s^4) &= \beta \log \lp \exp \lp \frac{\rmin}{\beta} - \log (2) \rp + \exp \lp \frac{C}{\beta} - \log (2) \rp \rp.
\end{align*}
Since $\rmax > \rmin$ and both $\exp (\cdot)$ and $\log (\cdot)$ are strictly increasing, we obtain the strict separation between the two terminal states.
\begin{align}
\label{eq:v_separation}
  V_{Q^{\star}_{r_{\beta}}} (s^3) > V_{Q^{\star}_{r_{\beta}}} (s^4).
\end{align}
Notice that this separation is inherited from the single preference comparison collected at $s^1$. The RL procedure transfers the learned preference to the terminal states $s^3$ and $s^4$, which are shared by $s^1$ and the uncovered state $s^2$.

Now we are ready to analyze the RLHF policy at the uncovered state $s^2$. Taking action $a^1$ at $s^2$ transitions to $s^3$ and taking action $a^2$ transitions to $s^4$. Then \cref{eq:soft_bellman_proof} implies that
\begin{align*}
  Q^{\star}_{r_{\beta}} (s^2, a^1) &= \widehat{r} (s^2, a^1) + \beta \log \lp \piref (a^1|s^2) \rp + V_{Q^{\star}_{r_{\beta}}} (s^3) = C - \beta \log (2) + V_{Q^{\star}_{r_{\beta}}} (s^3),
  \\
  Q^{\star}_{r_{\beta}} (s^2, a^2) &= \widehat{r} (s^2, a^2) + \beta \log \lp \piref (a^2|s^2) \rp + V_{Q^{\star}_{r_{\beta}}} (s^4) = C - \beta \log (2) + V_{Q^{\star}_{r_{\beta}}} (s^4).
\end{align*}
The two Q-values share the same reward and reference terms since $\widehat{r} (s^2, a^1) = \widehat{r} (s^2, a^2) = C$ and $\piref$ is uniform. Hence they differ only through the soft V-functions of the successor states. Combining with \cref{eq:v_separation} yields that
\begin{align*}
  Q^{\star}_{r_{\beta}} (s^2, a^1) > Q^{\star}_{r_{\beta}} (s^2, a^2).
\end{align*}
Since the softmax mapping in \cref{eq:soft_optimal_policy_proof} is strictly increasing in the Q-value, we conclude that RLHF identifies the optimal action $\pi^{\star} (s^2) = a^1$ at the uncovered state $s^2$.
\begin{align*}
  \pi^{\rlhf} (a^1|s^2) > \pi^{\rlhf} (a^2|s^2).
\end{align*}

Finally, we analyze the DPO policy at $s^2$. Instantiating \cref{eq:dpo} with the single comparison in $\prefdata$, the DPO objective is formulated as
\begin{align*}
   \pi^{\dpo} \in \argmax_{\pi} \log \sigmoid \Bigg( &\beta \log \frac{\pi (a^1|s^1)}{\piref (a^1|s^1)} + \beta \log \frac{\pi (a^1|s^3)}{\piref (a^1|s^3)} 
   \\
   &- \beta \log \frac{\pi (a^2|s^1)}{\piref (a^2|s^1)} - \beta \log \frac{\pi (a^1|s^4)}{\piref (a^1|s^4)} \Bigg).
\end{align*}
This objective involves the policy only at $s^1$, $s^3$ and $s^4$, and contains no term of $\pi (\cdot|s^2)$. Hence $\pi^{\dpo} (\cdot|s^2)$ can be an arbitrary distribution. Therefore, in contrast to RLHF, DPO fails to identify the optimal action at the state uncovered by the preference dataset, which completes the proof.
\end{proof}

\textbf{Relevance of the example to LLMs.} In the MDP used in the above proof, two different states lead to shared successor states. In LLMs, this structure arises naturally from how a transformer represents states. The transformer maps each prefix to a hidden representation and computes both the logits and the reward from it, so prefixes with similar representations are effectively treated as the same state. For example, consider two paraphrases of the same question, only one of which appears in the preference dataset. After the same partial answer is written to both, how the response should continue depends on their shared meaning rather than on the exact wording, and the transformer maps the two prefixes to similar representations. The two questions thus effectively share successor states, just as in our example. RLHF can then carry the value learned from the covered question back to the uncovered one through on-policy rollouts. DPO has no training signal on the uncovered question, so its behavior there is not guided by the values of the successor states. Function approximation may still let DPO generalize to the uncovered question, but only incidentally, when that question happens to resemble covered prompts in representation. What the policy does there is therefore determined by input similarity, not by which action leads to higher value, and no mechanism corrects it when the two diverge.

\subsection{Proof of Proposition \ref{prop:dpo_uncontrolled_kl}}
\label{subsec:proof_of_prop_dpo_uncontrolled_kl}

\begin{proof}
We prove the two parts of \cref{prop:dpo_uncontrolled_kl} in turn.

We first prove the claim that DPO does not effectively control the KL divergence from the reference model. Fix $C>0$. We consider a bandit problem (horizon $H=1$) with two actions $a^1, a^2$, where the preference dataset consists of the single comparison $a^1 \succ a^2$, and the reference policy is $\piref (a^1) = \exp (- (C+1)), \; \piref (a^2) = 1- \exp (- (C+1))$, which has full support. The DPO objective is
\begin{align}
\label{eq:binary_dpo_objective}
  J_{\dpo} (\pi (a^1))
  = \log \sigmoid \lp \beta \log \lp \pi (a^1) \cdot \exp (C+1) \rp - \beta \log \lp \frac{1 - \pi (a^1)}{1 - \exp (- (C+1))} \rp \rp
\end{align}
for $\pi(a^1)\in(0,1)$. By examining the one-sided asymptotic behavior as $\pi(a^1)\to0^+$ and $\pi(a^1)\to1^-$, we obtain the boundary values $J_{\dpo}(0)=-\infty$ and $J_{\dpo}(1)=0$. Let $z (\pi (a^1)) = \beta \log \lp \pi (a^1) \cdot \exp (C+1) \rp - \beta \log \lp \frac{1 - \pi (a^1)}{1 - \exp (- (C+1))} \rp$.  For every $\pi (a^1) \in (0,1)$,
\begin{align*}
  \frac{\mathrm{d} z}{\mathrm{d} \pi (a^1)} = \frac{\beta}{\pi (a^1) (1 - \pi (a^1))}>0,
  \qquad
  \frac{\mathrm{d}}{\mathrm{d}z}\log\sigma(z)=\sigma(-z)>0,
\end{align*}
so $J_{\dpo}$ is strictly increasing on $(0,1)$, and together with its values at the endpoints, $J_{\dpo}$ is strictly increasing on the whole closed interval $[0,1]$. Since $\Pi$ is compact and $J_{\dpo}$ is upper semicontinuous on $[0,1]$, the maximum is attained, and by strict monotonicity it is attained uniquely at $\pi (a^1)=1$: $\pi^{\dpo} (a^1) = 1$ and $\pi^{\dpo} (a^2) = 0$.

The KL divergence at this policy is,
\begin{align*}
  \KL \lp \pi^{\dpo}, \piref \rp
  =1\cdot\log\frac{1}{\exp (- (C+1))}
  +0\cdot\log\frac{0}{1-\exp (- (C+1))}
  = C+1 > C,
\end{align*}
proving the first part.

Then we prove the second claim that RLHF effectively controls the KL divergence. Fix an arbitrary MDP $\gM$ with horizon $H$, preference dataset $\prefdata$, and reference policy $\piref$. Since $\piref \in \Pi$ is a feasible choice in \cref{eq:rlhf_policy} and $\KL (\piref, \piref) = 0$, optimality of $\pi^{\rlhf}$ gives
\begin{align*}
  \mathbb{E}_{\tau \sim \pi^{\rlhf}} \left[ \sum_{h=1}^H \widehat{r} (s_h,a_h) \right] - \beta \KL (\pi^{\rlhf}, \piref)
  \; \geq \;
  \mathbb{E}_{\tau \sim \piref} \left[ \sum_{h=1}^H \widehat{r} (s_h,a_h) \right].
\end{align*}
Re-arranging the above inequality yields that
\begin{align*}
  \KL (\pi^{\rlhf}, \piref) \leq \mathbb{E}_{\tau \sim \pi^{\rlhf}} \left[ \sum_{h=1}^H \widehat{r} (s_h,a_h) \right] -   \mathbb{E}_{\tau \sim \piref} \left[ \sum_{h=1}^H \widehat{r} (s_h,a_h) \right] \leq \frac{H (\rmax - \rmin)}{\beta}. 
\end{align*}
The last inequality follows that $\widehat{r} (s, a) \in [\rmin, \rmax]$. Since $\gM$, $\prefdata$ and $\piref$ were arbitrary, this bound holds uniformly, proving the second part and completing the proof.
\end{proof}

\section{Proof of Results in Section \ref{sec:redpo}}
\label{sec:proof_of_results_in_section_redpo}

\subsection{Proof of Theorem \ref{thm:equivalence}}
\label{subsec:Proof-of-thm:equivalence}

\begin{proof}
We begin by proving the first claim. We first show that $r_{\widehat{Q}}$ is a feasible and optimal solution to the RLHF reward learning problem \cref{eq:bt_reward}. By the constraint in \cref{eq:redpo}, the implicit reward $r_{\widehat{Q}}(s_h, a_h) \in [R_{\min}, R_{\max}]$ for all $(s_h, a_h)$, so $r_{\widehat{Q}} \in \mathcal{R}$.  Moreover, substituting $r_Q$ for $r$ in \cref{eq:bt_reward}, the reward learning objective becomes
  \begin{align*}
      &\quad \mathbb{E}_{(s_1, \tau^w, \tau^l)\sim\prefdata}\!\left[\log\sigma\!\left(r_Q(\tau^w) - r_Q(\tau^l)\right)\right]
      \\
      &= \mathbb{E}_{(s_1, \tau^w,\tau^l)\sim\prefdata}\!\left[\log\sigma\!\left(\sum_{h=1}^H\bigl(r_Q(s_h^w,a_h^w)-r_Q(s_h^l,a_h^l)\bigr)\right)\right],
  \end{align*}
  which is exactly the objective of \cref{eq:redpo}.  Since $\widehat{Q}$ maximizes this objective over all $Q \in \mathcal{Q}$ satisfying $r_Q \in \mathcal{R}$, it follows that $r_{\widehat{Q}}$ maximizes the RLHF reward learning objective over $\mathcal{R}$, 
  \begin{align*}
      r_{\widehat{Q}} \in \argmax_{r \in \gR} \; \mathbb{E}_{(s_1, \tau^{w}, \tau^{l}) \sim \prefdata} \ls
\log \sigma \lp \sum_{h=1}^H r(s^w_h, a^w_h) - \sum_{h=1}^H r(s^l_h, a^l_h) \rp \rs.
  \end{align*}
  
  Then we show that $\widehat{Q}$ satisfies the Bellman optimality equation for the KL-regularized RL problem with reward $r_{\widehat{Q}}$. According to the definition of the implicit reward, we have that
  \begin{align*}
      r_{\widehat{Q}}(s_h, a_h) = \widehat{Q}(s_h, a_h) - \beta\log\pi^{\mathrm{ref}}(a_h|s_h) - \beta\,\mathrm{LSE}(\widehat{Q}/\beta)(s_{h+1}),
  \end{align*}
  for all $(s_h, a_h, h)$.  Rearranging the above equation yields that
  \begin{align*}
      \widehat{Q}(s_h, a_h) = r_{\widehat{Q}} (s_h, a_h) + \beta\log\pi^{\mathrm{ref}}(a_h|s_h) + \beta\,\mathrm{LSE}(\widehat{Q}/\beta)(s_{h+1}).
  \end{align*}
  This is precisely the soft Bellman optimality equation for the KL-regularized RL problem \cref{eq:rlhf_policy}, confirming that $\widehat{Q} = Q^{\star}_{r_\beta}$.
  
 Finally, by the standard result of maximum-entropy RL, the unique optimal policy for the KL-regularized problem \cref{eq:rlhf_policy} is the softmax policy with respect to $Q^{\star}_{r_{\beta}}$:
  \begin{align*}
      \pi^{\rlhf}(a_h|s_h) = \frac{\exp(\widehat{Q}(s_h,a_h)/\beta)}{\sum_{a'}\exp(\widehat{Q}(s_h,a')/\beta)} = \pi_{\widehat{Q}}(a_h|s_h).
  \end{align*}
  Hence $\pi_{\widehat{Q}} = \pi^{\rlhf}$, which completes the proof of the first claim.

Then we prove the second claim. Since $\pi_{\widehat{Q}}(\cdot|s_h) = \softmax(\widehat{Q}(s_h,\cdot)/\beta)$, we have $\log\pi_{\widehat{Q}}(a_h|s_h) = \widehat{Q}(s_h,a_h)/\beta - \lse(\widehat{Q}/\beta)(s_h)$, where $\lse(\widehat{Q}/\beta)(s_h) = \log (\sum_{a \in \gA} \exp (\widehat{Q} (s_h, a)/\beta))$. Then we have that
  \begin{align*}
      \log\frac{\pi_{\widehat{Q}}(a_h|s_h)}{\piref(a_h|s_h)}
      &= \frac{\widehat{Q}(s_h,a_h)}{\beta} - \lse(\widehat{Q}/\beta)(s_h) - \log\piref(a_h|s_h)
      \\
      &= \frac{r_{\widehat{Q}}(s_h,a_h)}{\beta} + \lse(\widehat{Q}/\beta)(s_{h+1}) - \lse(\widehat{Q}/\beta)(s_h),
  \end{align*}
  where the second equality uses the definition $r_{\widehat{Q}}(s_h,a_h) = \widehat{Q}(s_h,a_h) - \beta\log\piref(a_h|s_h) - \beta\,\lse(\widehat{Q}/\beta)(s_{h+1})$. Summing over $h = 1, \ldots, H$ and applying telescoping cancellation with the terminal condition $\lse(\widehat{Q}/\beta)(s_{H+1}) = 0$,
  \begin{align*}
      \sum_{h=1}^H \log\frac{\pi_{\widehat{Q}}(a_h|s_h)}{\piref(a_h|s_h)}
      = \frac{1}{\beta}\sum_{h=1}^H r_{\widehat{Q}}(s_h,a_h) - \lse(\widehat{Q}/\beta)(s_1).
  \end{align*}
  Taking expectations over $\tau \sim \pi_{\widehat{Q}}$,
  \begin{align*}
      \expect_{\tau\sim\pi_{\widehat{Q}}}\ls\sum_{h=1}^H \KL\lp\pi_{\widehat{Q}}(\cdot|s_h), \piref(\cdot|s_h)\rp\rs
      &= \frac{1}{\beta}\expect_{\tau\sim\pi_{\widehat{Q}}}\ls\sum_{h=1}^H r_{\widehat{Q}}(s_h,a_h)\rs - \lse(\widehat{Q}/\beta)(s_1).
  \end{align*}
  The Bellman constraint in \cref{eq:redpo} gives $r_{\widehat{Q}}(s_h,a_h) \in [R_{\min}, R_{\max}]$ for all $(s_h,a_h)$. For the first term, $r_{\widehat{Q}} \leq R_{\max}$ implies 
  \begin{align*}
      \frac{1}{\beta}\sum_{h=1}^H r_{\widehat{Q}}(s_h,a_h) \leq \frac{HR_{\max}}{\beta}.
  \end{align*}
  For the second term, the soft value $\beta\lse(\widehat{Q}/\beta)(s_1)$ admits the variational form of
  \begin{align*}
      \beta\lse(\widehat{Q}/\beta)(s_1) &= \max_{\mu}\expect_{\tau\sim\mu}\ls\sum_{h=1}^H \lp r_{\widehat{Q}}(s_h,a_h) - \beta\KL\lp\mu(\cdot|s_h), \piref(\cdot|s_h)\rp\rp\rs \\
      &\geq \expect_{\tau\sim\piref}\ls\sum_{h=1}^H r_{\widehat{Q}}(s_h,a_h)\rs 
      \\
      &\geq HR_{\min},
  \end{align*}
  where the first inequality takes $\mu = \piref$ (so the KL term vanishes) and the second uses $r_{\widehat{Q}} \geq R_{\min}$. Hence $\lse(\widehat{Q}/\beta)(s_1) \geq \frac{HR_{\min}}{\beta}$, so $-\lse(\widehat{Q}/\beta)(s_1) \leq -\frac{HR_{\min}}{\beta}$. Together, we can obtain
  \begin{align*}
      \expect_{\tau\sim\pi_{\widehat{Q}}}\ls\sum_{h=1}^H \KL\lp\pi_{\widehat{Q}}(\cdot|s_h), \piref(\cdot|s_h)\rp\rs
      \leq \frac{HR_{\max}}{\beta} - \frac{HR_{\min}}{\beta} = \frac{H(R_{\max} - R_{\min})}{\beta},
  \end{align*}
  which finishes the proof of the second claim.
  \end{proof}

\section{Experimental Details}
\label{sec:experimental_details}

\subsection{Preference Data}
\label{subsec:preference_data}

Following the Instruct setting of SimPO \citep{meng2024simpo}, we construct a preference dataset for each model using prompts from the binarized UltraFeedback dataset. Specifically, we sample multiple responses to each prompt from the corresponding SFT model, score them with \texttt{ArmoRM-Llama3-8B-v0.1}, and select the highest-scoring and lowest-scoring responses as the preferred and dispreferred responses, respectively. This procedure produces preference pairs that better match the initial policy's response distribution. The resulting preference dataset is fixed during training; VfDPO additionally generates fresh on-policy rollouts to evaluate its Bellman penalty.

\subsection{Implementation and Training Configuration}
\label{subsec:training_configuration}

\textbf{Implementations.}
We use the implementations of IPO, SimPO, ORPO and DPO in \href{https://github.com/modelscope/ms-swift}{ms-swift}~4.0.4, and implement VfDPO within the same framework. For SimPO, we set \texttt{cpo\_alpha=0} to use the pure preference objective without an auxiliary SFT loss. PPO and GRPO are implemented using \href{https://github.com/volcengine/verl}{verl}~0.7.1. For each model, the direct preference optimization methods use the same initial checkpoint and the same preference dataset described in \cref{sec:experiments}. VfDPO combines this preference data with rollouts from the policy being optimized, as specified in \cref{algo:main}.

\textbf{Training configuration.}
We use full-parameter fine-tuning with BF16 precision. The base training configuration for the ms-swift experiments is summarized in \cref{tab:training_configuration}. We train for one epoch with a learning rate of $10^{-6}$ and cosine decay, without warmup. The optimizer is fused AdamW with weight decay $0.1$, momentum coefficients $(0.9,0.95)$ and numerical stability constant $10^{-8}$. We clip the gradient norm at $1.0$. Each device processes a mini-batch of four preference pairs, and gradients are accumulated over four steps. Thus, with $N_{\mathrm{dp}}$ data-parallel workers, the effective batch size is $16N_{\mathrm{dp}}$ preference pairs per optimizer update. The maximum input sequence length is $4096$ tokens.

\begin{table}[t]
\centering
\small
\begin{tabular}{@{}ll@{}}
\toprule
Hyperparameter & Value \\
\midrule
Fine-tuning & Full parameters \\
Precision & BF16 \\
Training epochs & $1$ \\
Per-device batch size & $4$ preference pairs \\
Gradient accumulation steps & $4$ \\
Effective batch size & $16N_{\mathrm{dp}}$ preference pairs \\
Learning rate & $10^{-6}$ \\
Learning rate schedule & Cosine decay \\
Warmup ratio / steps & $0$ / $0$ \\
Optimizer & Fused AdamW \\
Adam momentum coefficients & $(0.9,0.95)$ \\
Adam numerical stability constant & $10^{-8}$ \\
Weight decay & $0.1$ \\
Maximum gradient norm & $1.0$ \\
Maximum sequence length & $4096$ tokens \\
VfDPO rollouts per prompt & $2$ \\
Maximum VfDPO rollout length & $2048$ tokens \\
\bottomrule
\end{tabular}
\caption{Base training configuration for the ms-swift experiments. $N_{\mathrm{dp}}$ denotes the number of data-parallel workers. The final two rows apply to VfDPO's on-policy rollouts.}
\label{tab:training_configuration}
\end{table}

\textbf{VfDPO rollouts and penalty.}
For each prompt in a preference mini-batch, VfDPO generates two responses from the current policy, with at most $2048$ generated tokens per response. PPO and GRPO also generate two responses per prompt (\texttt{rollout\_n=2}) to match VfDPO's rollout count; this corresponds to a group size of $G=2$ for GRPO. We compute the Bellman penalty on VfDPO's freshly generated responses and stop the gradient through the successor value, following \cref{eq:loss_redpo}. In the implementation, the squared residual is averaged over valid generated response tokens. This token-mean reduction sets the scale of the penalty coefficient $\alpha$. The selected VfDPO configuration is $\beta=0.02$ and $\alpha=0.04$ for both models.

\subsection{Chat Templates}
\label{subsec:chat_templates}

We use the following model-specific chat templates in all experiments. For reproducibility, we fix the date in the Llama system prompt to \texttt{Today Date: 01 Jun 2026} for every run.

\begin{aibox}{issueblue}{Llama 3.2 Instruct}
\footnotesize
\begin{verbatim}
<|begin_of_text|><|start_header_id|>system<|end_header_id|>

Cutting Knowledge Date: December 2023
Today Date: 01 Jun 2026

<|eot_id|><|start_header_id|>user<|end_header_id|>

{user_message}<|eot_id|><|start_header_id|>assistant<|end_header_id|>

{assistant_response}<|eot_id|>
\end{verbatim}
\end{aibox}

\begin{aibox}{issueblue}{Qwen 2.5 Instruct}
\footnotesize
\begin{verbatim}
<|im_start|>system
You are Qwen, created by Alibaba Cloud. You are a helpful assistant.
<|im_end|>
<|im_start|>user
{user_message}<|im_end|>
<|im_start|>assistant
{assistant_response}<|im_end|>
\end{verbatim}
\end{aibox}

\subsection{Objectives and Hyperparameter Search}
\label{subsec:objectives_search}

\Cref{tab:objectives_search} summarizes the optimization objectives and hyperparameter search ranges, which are shared by both models. Each searched parameter has four candidate values, except for SimPO, whose $\beta$ and $\gamma$ each have three candidates. For PPO and GRPO, we search only the KL coefficient $\beta_{\mathrm{KL}}$, keeping the rollout count fixed at two responses per prompt. The selected hyperparameters for each model are reported in \cref{tab:selected_hyperparameters}.
\begin{table}[t]
\centering
\small
\setlength{\tabcolsep}{4pt}
\renewcommand{\arraystretch}{1.5}
\begin{tabular}{@{}lp{0.50\textwidth}p{0.30\textwidth}@{}}
\toprule
Method & Objective to minimize & Grid-search range \\
\midrule
IPO
& $\mathbb{E}_{\prefdata}\big[(\overline{d}_\theta-\frac{1}{2\beta})^2\big]$
& $\beta$: $\{0.01,0.05,0.1,0.2\}$ \\
SimPO
& $-\mathbb{E}_{\prefdata}\log\sigma\big(\beta(\overline{z}_\theta^w-\overline{z}_\theta^l)-\gamma\big)$
& $\beta$: $\{1.0,2.0,3.0\}$\newline
  $\gamma$: $\{0.5,1.0,1.2\}$ \\
ORPO
& $\mathbb{E}_{\prefdata}\big[-\overline{z}_\theta^w-\lambda\log\sigma(\omega_\theta^w-\omega_\theta^l)\big]$
& $\lambda$: $\{0.1,0.2,0.5,1.0\}$ \\
DPO
& $-\mathbb{E}_{\prefdata}\log\sigma(\beta d_\theta)$
& $\beta$: $\{0.01,0.02,0.05,0.1\}$ \\
PPO
& $-\mathbb{E}_{\tau\sim\pi_\theta}\widehat{r}(\tau)+\beta_{\mathrm{KL}}\KL(\pi_\theta,\piref)$
& $\beta_{\mathrm{KL}}$:\newline
  $\{0.0001,0.0005,0.001,0.005\}$ \\
GRPO
& $-\mathbb{E}_{\tau\sim\pi_\theta}\widehat{r}(\tau)+\beta_{\mathrm{KL}}\KL(\pi_\theta,\piref)$
& $\beta_{\mathrm{KL}}$: $\{0.001,0.005,0.01,0.02\}$ \\
VfDPO
& $-\mathbb{E}_{\prefdata}\log\sigma(\beta d_\theta)+\alpha\mathcal{B}(\theta)$
& $\beta$: $\{0.01,0.02,0.05,0.1\}$\newline
  $\alpha$: $\{0.02,0.04,0.06,0.08\}$ \\
\bottomrule
\end{tabular}
\caption{Preference optimization objectives and hyperparameter search ranges, shared by both models. $\beta_{\mathrm{KL}}$ is the RLHF KL coefficient. PPO and GRPO share the displayed RL objective but use different advantage estimators; only their KL coefficients are searched.}
\label{tab:objectives_search}
\end{table}

\begin{table}[t]
\centering
\small
\setlength{\tabcolsep}{8pt}
\begin{tabular}{@{}llll@{}}
\toprule
Method & Parameter & Qwen2.5-7B-Instruct & Llama-3.2-3B-Instruct \\
\midrule
IPO & $\beta$ & $0.05$ & $0.1$ \\
SimPO & $\beta$ & $2.0$ & $1.0$ \\
      & $\gamma$ & $1.2$ & $0.5$ \\
ORPO & $\lambda$ & $1.0$ & $0.5$ \\
DPO & $\beta$ & $0.02$ & $0.02$ \\
PPO & $\beta_{\mathrm{KL}}$ & $0.001$ & $0.001$ \\
GRPO & $\beta_{\mathrm{KL}}$ & $0.01$ & $0.01$ \\
VfDPO & $\beta$ & $0.02$ & $0.02$ \\
      & $\alpha$ & $0.04$ & $0.04$ \\
\bottomrule
\end{tabular}
\caption{Selected hyperparameters for the two instruction-tuned models. VfDPO, PPO and GRPO each use two on-policy rollouts per prompt for both models.}
\label{tab:selected_hyperparameters}
\end{table}

\subsection{Evaluation Protocol}
\label{subsec:evaluation_protocol}

\textbf{Preference benchmarks.}
We evaluate instruction-following and conversational quality using the
official implementations of
\href{https://github.com/tatsu-lab/alpaca_eval}{AlpacaEval~2} and
\href{https://github.com/lmarena/arena-hard-auto}{Arena-Hard~v0.1}.
For AlpacaEval~2, we report the raw win rate (WR) and length-controlled
win rate (LC); for Arena-Hard~v0.1, we report WR and the style-controlled
win rate (SC). These controlled metrics help account for response-length
and formatting biases in pairwise judgments.
All methods follow the same evaluation and judging protocol within each
benchmark. \Cref{tab:evaluation_protocol} summarizes the evaluation
frameworks, judge models, and reported metrics.

\begin{table}[t]
\centering
\small
\setlength{\tabcolsep}{4pt}
\begin{tabular}{@{}llll@{}}
\toprule
Benchmark & Implementation & Judge & Metrics \\
\midrule
AlpacaEval~2 & Official & DeepSeek~v3.2 & WR, LC \\
Arena-Hard~v0.1 & Official & GPT-4.1-2025-04-14 & WR, SC \\
\bottomrule
\end{tabular}
\caption{Evaluation frameworks, judge models and reported metrics for preference evaluation. WR denotes raw win rate, LC denotes length-controlled win rate, and SC denotes style-controlled win rate.}
\label{tab:evaluation_protocol}
\end{table}

\textbf{General capabilities.}
We also use OpenCompass to evaluate GPQA Diamond, MMLU, ARC-C, HellaSwag, WinoGrande, GSM8K and MATH. The SFT checkpoint and its preference-tuned policies are evaluated under the same task configuration, so that changes in performance measure the effect of preference optimization. We report the task-specific scores to retain the distinction between knowledge, commonsense reasoning and mathematical abilities.

\subsection{Validating the AlpacaEval Judge}
\label{subsec:judge_validation}

The retirement schedule of the GPT-4o model recommended by AlpacaEval raises a reproducibility concern for evaluations that depend on its continued availability. We therefore use DeepSeek~v3.2 as the AlpacaEval~2 judge. To assess this choice, we apply the judge-quality evaluation procedure provided by the official AlpacaEval repository, comparing agreement with human judgments, correlations with human-based model rankings, bias, variance and preference tendencies.

\Cref{tab:judge_validation} reports the results. DeepSeek~v3.2 achieves a human agreement rate of $68.26\%$, compared with $69.17\%$ for GPT-4 and $65.73\%$ for GPT-4 Turbo. Its Spearman and Pearson correlations are $0.92$ and $0.82$, respectively, between those of GPT-4 and GPT-4 Turbo. These results indicate that DeepSeek~v3.2 provides judgments of comparable quality to the GPT-4 evaluators considered here. Its measured preferences for longer answers, lists and the first answer are also similar in magnitude to those of these evaluators. We use the same DeepSeek judge for every method in the AlpacaEval~2 comparison.

\begin{table}[t]
\centering
\scriptsize
\setlength{\tabcolsep}{3pt}
\resizebox{\textwidth}{!}{%
\begin{tabular}{@{}lrrrrrrrr@{}}
\toprule
Evaluator
& \begin{tabular}{@{}r@{}}Human\\agreement (\%)\end{tabular}
& \begin{tabular}{@{}r@{}}Spearman\\corr.\end{tabular}
& \begin{tabular}{@{}r@{}}Pearson\\corr.\end{tabular}
& Bias & Variance
& \begin{tabular}{@{}r@{}}Prefer\\longer\end{tabular}
& \begin{tabular}{@{}r@{}}Prefer\\lists\end{tabular}
& \begin{tabular}{@{}r@{}}Prefer\\first\end{tabular} \\
\midrule
GPT-4 & 69.17 & 0.97 & 0.93 & 28.40 & 14.62 & 0.68 & 0.73 & 0.50 \\
DeepSeek~v3.2 & 68.26 & 0.92 & 0.82 & 29.94 & 11.12 & 0.67 & 0.70 & 0.52 \\
GPT-4 Turbo & 65.73 & 0.78 & 0.77 & 33.90 & 23.65 & 0.61 & 0.57 & 0.53 \\
Humans & 65.66 & 1.00 & 1.00 & 0.00 & 34.34 & 0.64 & 0.60 & 0.52 \\
Claude & 65.32 & 0.93 & 0.90 & 32.41 & 18.48 & 0.66 & 0.67 & 0.49 \\
text-davinci-003 & 64.08 & 0.85 & 0.83 & 33.80 & 22.72 & 0.70 & 0.66 & 0.47 \\
\bottomrule
\end{tabular}%
}
\caption{Judge quality measured using the official AlpacaEval evaluation procedure. The final three columns give the probabilities of preferring a longer answer, an answer with a list, and the first answer, respectively. DeepSeek~v3.2 has human agreement and ranking correlations comparable to the GPT-4 evaluators in this comparison.}
\label{tab:judge_validation}
\end{table}

\section{Additional Experiments}
\label{sec:add_exp}

We further apply VfDPO to continuous control tasks to assess its empirical effectiveness beyond LLM alignment.

\subsection{Setup}
\textbf{Environment.} We consider two continuous-control benchmarks: five MuJoCo locomotion tasks, Hopper, Walker2d, Ant,
HalfCheetah, and Swimmer, and two robot manipulation tasks, Can and
Lift. The manipulation tasks use robosuite simulation environments and Robomimic benchmark \citep{ajay2021robomimic}.
For each environment, the evaluations are averaged over five independent runs with different random seeds.
Policy performance is evaluated using Monte Carlo estimation over 10 rollout trajectories per evaluation.
We report the mean and standard deviation of the evaluation scores, each averaged separately over the final five evaluations through the training process.

\textbf{Dataset.} For the MuJoCo environments, we follow \citet{kim2023pt}, constructing preference datasets by uniformly sampling trajectory segments from the D4RL Medium-Replay datasets. We use the ground-truth rewards to label the preferred and dispreferred segments. 
The datasets contain 500 preference queries with a segment length of 100.
During training, we randomly subsample segments of length 64 from these segments.
For the RoboMimic tasks, preference datasets are constructed by \citet{kim2023pt} from the the proficient-human (\texttt{ph}) dataset using human annotations.
The datasets contain 100 preference queries with a segment length of 50.
During training, we randomly sample subsegments of length 32 from these segments.

\textbf{Baselines and Implementations.} We consider two baselines: direct preference optimization (DPO) \citep{rafailov2023direct} and reinforcement learning from human feedback (RLHF)\citep{christiano2017deep}.

Since the action space is continuous in continuous control tasks, we cannot directly compute the value function as \(V(s)=\log\sum_{a}\exp(Q(s,a))\) or derive the policy directly from the Q-function. Our VfDPO implementation follows the training framework of
IQL~\citep{ilya2022iql}, maintaining a Q-function $Q_{\theta}$,
a value function $V_{\psi}$, and a policy $\pi_{\phi}$.

The value function $V_{\psi}$ is trained via expectile regression to approximate the upper expectile of $Q_{\hat{\theta}}$ over data-supported actions, using the
following loss
\begin{align}
    L_V(\psi)
    =
    \mathbb{E}_{(s,a)\sim\mathcal{D}}
    \left[
    L_2^{\tau}\left(Q_{\hat{\theta}}(s,a)-V_{\psi}(s)\right)
    \right].
\end{align}
where $L_2^{\tau}(u)=\left|\tau -   \mathbb{1} (u<0)\right|u^2$. Here, \(\tau\) specifies the expectile of \(Q\) estimated by \(V\), and minimizing this loss yields a value function as a computationally tractable surrogate for the soft value.

The policy $\pi_{\phi}$ is optimized by advantage-weighted regression using the
advantage $Q_{\theta}(s,a)-V_{\psi}(s)$, with the following loss
\begin{align}
    L_{\pi}(\phi)
    =
    -\mathbb{E}_{(s,a)\sim\mathcal{D}}
    \left[
    \exp\left(\beta\left(Q_{\hat{\theta}}(s,a)-V_{\psi}(s)\right)\right)
    \log \pi_{\phi}(a\mid s)
    \right].
\end{align}
Optimizing this objective yields a policy that maximizes the Q-function.

Now in the continuous action space, the intractable value function \(V_{Q_\theta}(s_{h+1})=\beta\,\mathrm{LSE}\bigl(Q_\theta(s_{h+1},\cdot)/\beta\bigr)\) in \cref{eq:loss_redpo} can now be approximated by the learned value function \(V_{\psi}(s_{h+1})\), with gradients stopped through $V_{\psi}$ during
the Q update. The resulting objective is
\begin{align}
\label{eq:loss_q}
  \gL_{Q}(\theta) := {} & \mathbb{E}_{(\tau^w, \tau^l) \sim \prefdata}
  \Bigg[\log\sigma\Bigg(
    \sum_{h=1}^H \Big( Q_\theta(s^w_h, a^w_h) - \mathrm{SG}\big(V_{\psi}(s^w_{h+1})\big) \Big) 
    - \sum_{h=1}^H \Big( Q_\theta(s^l_h, a^l_h) - \mathrm{SG}\big(V_{\psi}(s^l_{h+1})\big) \Big)
  \Bigg)\Bigg] \nonumber \\
  & - \alpha \, \mathbb{E}_{\tau \sim \gD^{\text{on}}} \ls \sum_{h=1}^H \Big( Q_{\theta}(s_h, a_h) - \mathrm{SG}\big(V_{\psi}(s_{h+1})\big) \Big)^2 \rs.
\end{align}
Eq.~\eqref{eq:loss_q} is the continuous-action counterpart of \cref{eq:loss_redpo} for optimizing the Q-function. The two objectives differ mainly in the value term: instead of computing the soft value $V_{Q_\theta}$ via $\mathrm{LSE}$ over $Q_\theta$, Eq.~\eqref{eq:loss_q} uses the learned value function $V_{\psi}$, which makes
the objective applicable to continuous action spaces. Note that we drop the reference term $\beta\log\pi^{\text{ref}}(a_h|s_h)$ from the Bellman target in Eq.~\eqref{eq:loss_q}, since the KL constraint toward a reference policy is not commonly used in continuous-control tasks.

\subsection{Results}
\begin{figure}[htbp]
  \centering
  \includegraphics[width=\textwidth]{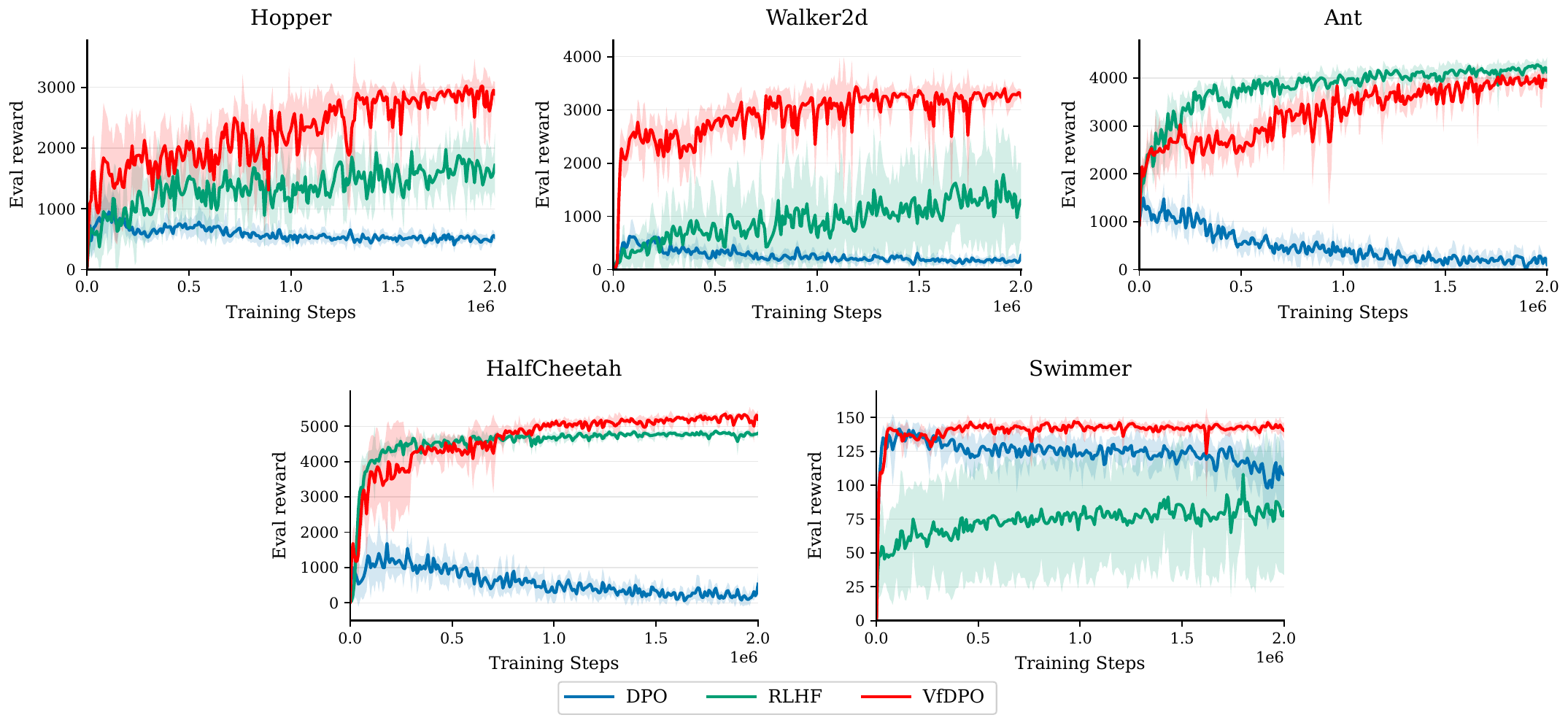}
  \caption{Performance curves with respect to training steps on 5 MuJoCo tasks.}
  \label{fig:mujoco_curve}
\end{figure}

\textbf{Results on MuJoCo.} \cref{fig:mujoco_curve} presents the performance of the three algorithms on the MuJoCo environments. 
First, on all five tasks, VfDPO outperforms DPO and achieves performance comparable to or even better than RLHF, demonstrating its effectiveness. The limited final performance of DPO relative to VfDPO can be attributed to VfDPO’s use of online interaction and Bellman constraints leading to generalization beyond preference datasets. This observation is consistent with the theoretical analysis in Proposition~\ref{prop:no_on_policy_improvement}.

Second, by eliminating the explicit reward function, VfDPO achieves more stable training and better final performance than RLHF.
VfDPO maintains stable performance throughout training, whereas the wide shaded regions around the RLHF training curves indicate high variance. As shown in \cref{tab:mujoco_final}, VfDPO achieves better or comparable final performance relative to RLHF across all environments, demonstrating its effectiveness.
\begin{table}[H]
\centering
\small
\begin{tabular}{lrrr}
\toprule
Environment & DPO & RLHF & VfDPO (Ours) \\
\midrule
Hopper 
& 496.3 {\scriptsize$\pm$ 44.0} 
& 1622.3 {\scriptsize$\pm$ 182.5} 
& \textbf{2848.6} {\scriptsize$\pm$ \textbf{119.3}} \\

Walker2d 
& 169.8 {\scriptsize$\pm$ 62.3} 
& 1369.1 {\scriptsize$\pm$ 842.6} 
& \textbf{3275.3} {\scriptsize$\pm$ \textbf{93.2}} \\

Ant 
& 190.2 {\scriptsize$\pm$ 101.4} 
& \textbf{4227.7} {\scriptsize$\pm$ \textbf{87.0}} 
& 3916.0 {\scriptsize$\pm$ 84.3} \\

HalfCheetah 
& 195.9 {\scriptsize$\pm$ 85.9} 
& 4770.5 {\scriptsize$\pm$ 22.2} 
& \textbf{5230.4} {\scriptsize$\pm$ \textbf{78.4}} \\

Swimmer 
& 106.0 {\scriptsize$\pm$ 23.7} 
& 81.3 {\scriptsize$\pm$ 47.0} 
& \textbf{143.1} {\scriptsize$\pm$ \textbf{3.2}} \\

\bottomrule
\end{tabular}

\caption{Performance on five MuJoCo tasks. The reported results are mean ± standard deviation over five random seeds.}
\label{tab:mujoco_final}
\end{table}

\textbf{Results on RoboMimic.} On the RoboMimic environments, the performance advantages of VfDPO are further demonstrated in \cref{tab:robomimic_final}.
First, VfDPO substantially outperforms both DPO and RLHF in the Can and Lift environments, demonstrating its effectiveness on manipulation tasks. Second, DPO even outperforms RLHF in these environments. The results in the Oracle Reward column suggest that training an online RL algorithm in RoboMimic is challenging even with access to the ground-truth reward, as also noted by \citet{ajay2021robomimic}. These results highlight another advantage of VfDPO: it combines the stable optimization characteristics of DPO with the generalization capability provided by online Bellman constraints. As a result, VfDPO achieves greater online interaction efficiency and the highest task success rates in these environments.

\begin{table}[H]

\centering

\small

\begin{tabular}{lrrrr}

\toprule

Environment 
& Oracle Reward
& DPO 
& RLHF
& VfDPO \\

\midrule

Can
& 16.3 {\scriptsize$\pm$ 10.21}
& 10.7 {\scriptsize$\pm$ 4.5}
& 2.7 {\scriptsize$\pm$ 3.6}
& \textbf{47.5} {\scriptsize$\pm$ \textbf{9.26}} \\

Lift
& 26.1 {\scriptsize$\pm$ 15.91}
& 43.0 {\scriptsize$\pm$ 12.8}
& 23.5 {\scriptsize$\pm$ 32.2}
& \textbf{82.2} {\scriptsize$\pm$ \textbf{6.37}} \\

\bottomrule

\end{tabular}

\caption{Task success rates on RoboMimic. The reported results are obtained by averaging the mean and standard deviation over five independent random seeds. Oracle Reward denotes training with the ground-truth environment reward.}

\label{tab:robomimic_final}

\end{table}

\end{document}